\pdfoutput=1

\documentclass{article}

\usepackage{microtype}
\usepackage{graphicx}
\usepackage{subcaption}
\usepackage{booktabs}
\usepackage{multirow}
\usepackage{array}
\usepackage{float}
\usepackage{xcolor}
\usepackage{hyperref}

\usepackage[preprint]{icml2027}
\usepackage{enumitem}
\setlist{topsep=3pt,itemsep=2pt,parsep=0pt,leftmargin=*}
\usepackage[bottom]{footmisc}
\AtBeginDocument{%
  \setlength{\abovedisplayskip}{6pt plus 1.5pt minus 1.5pt}%
  \setlength{\belowdisplayskip}{6pt plus 1.5pt minus 1.5pt}%
  \setlength{\abovedisplayshortskip}{4pt plus 1pt minus 1pt}%
  \setlength{\belowdisplayshortskip}{4pt plus 1pt minus 1pt}%
}
\usepackage[T1]{fontenc}

\usepackage{amsmath}
\usepackage{amssymb}
\usepackage{mathtools}
\usepackage[capitalize,noabbrev]{cleveref}

\icmltitlerunning{MoMoBench: Benchmarking Agentic 3D Modeling and Motion}

\makeatletter
\def\@sict#1#2#3#4#5#6[#7]#8{\ifnum #2>\c@secnumdepth
    \def\@svsec{}\else
    \refstepcounter{#1}\edef\@svsec{\csname the#1\endcsname}\fi
  \@tempskipa #5\relax
  \ifdim \@tempskipa>\z@
    \begingroup #6\relax
    \@hangfrom{\hskip #3\relax\@svsec\hskip 0.55em}{\interlinepenalty \@M #8\par}
    \endgroup
    \csname #1mark\endcsname{#7}\addcontentsline
    {toc}{#1}{\ifnum #2>\c@secnumdepth \else
        \protect\numberline{\csname the#1\endcsname}\fi
      #7}\else
    \def\@svsechd{#6\hskip #3\@svsec #8\csname #1mark\endcsname
      {#7}\addcontentsline
      {toc}{#1}{\ifnum #2>\c@secnumdepth \else
          \protect\numberline{\csname the#1\endcsname}\fi
        #7}}\fi
  \@xsect{#5}}
\renewcommand{\paragraph}{\@startsection{paragraph}{4}{\z@}{0.45ex plus 0.2ex minus 0.1ex}{-0.55em}{\normalsize\bfseries}}

\renewcommand{\printAffiliationsAndNotice}[1]{\global\icml@noticeprintedtrue%
  \stepcounter{@affiliationcounter}%
  {\let\thefootnote\relax\footnotetext{\noindent\raggedright\ificmlshowauthors #1\fi%
      \forloop{@affilnum}{1}{\value{@affilnum} < \value{@affiliationcounter}}{%
        \textsuperscript{\arabic{@affilnum}}\ifcsname @affilname\the@affilnum\endcsname%
          \csname @affilname\the@affilnum\endcsname%
        \fi%
      }.%
      \ifdefined\icmlcorrespondingauthor@text
        \ Correspondence to: \icmlcorrespondingauthor@text.%
      \fi
      \\[4pt]
      \Notice@String
    }%
  }%
}
\makeatother

\begin{document}

\twocolumn[
  \icmltitle{MoMoBench: Benchmarking Agentic 3D Modeling and Motion}

  \begin{icmlauthorlist}
    \icmlauthor{Xiaowen Yang}{baidu}
    \icmlauthor{Xiangkun Hu}{baidu}
    \icmlauthor{Zhengfan Wu}{baidu}
  \end{icmlauthorlist}

  \icmlaffiliation{baidu}{Baidu}
  \icmlcorrespondingauthor{Xiaowen Yang}{\mbox{yangxiaowen03@baidu.com}}

  \icmlkeywords{Agentic 3D Modeling, Blender, Benchmark, Full-Timeline Animation, Motion Verification, Evaluation}

  \vskip 0.08in
  \begin{center}
    \small
    \textbf{Homepage:}\; \href{https://ernie-research.github.io/MoMoBench/}{\textcolor[HTML]{1B365D}{\underline{MoMoBench}}}
    \quad\textbar\quad
    \textbf{GitHub:}\; \href{https://github.com/ernie-research/MoMoBench}{\textcolor[HTML]{1B365D}{\underline{MoMoBench Repo}}}
    \quad\textbar\quad
    \textbf{Hugging Face:}\; \href{https://huggingface.co/datasets/ernie-research/MoMoBench}{\textcolor[HTML]{1B365D}{\underline{MoMoBench Dataset}}}
  \end{center}
  \vskip 0.12in
]

\printAffiliationsAndNotice{}

\begin{abstract}
We introduce MoMoBench, a benchmark comprised of end-to-end tasks for evaluating LLMs' capability to build animated 3D Blender projects from natural-language briefs. Beyond static 3D modeling, MoMoBench evaluates diverse animation and physical motion---including rigging, articulated mechanisms, shape keys, camera choreography, and dynamics---while deploying 15 specialized probes to catch fine-grained geometric, kinematic, and temporal failures missed by static renders. MoMoBench comprises 303 real-world production briefs macro-balanced across 101 categories of environments, objects, and characters, paired with 14,064 task-specific rubrics covering scene structure, appearance, and motion. Without assuming a reference mesh, our deliverable-only multi-layer verifier inspects the submitted native \emph{final.blend} project and video directly via programmatic probes, adaptive multi-view rendering, and 5-vote visual judging. Calibrated against 5,292 blind human annotator votes over paired videos and interactive 360$^\circ$ models, it achieves 81.8\% pairwise agreement with 0.911 ROC-AUC against human consensus. Evaluating 15 frontier models with dedicated agent harnesses across 4,545 deliveries shows that 70.7\% fail defect checks---exposing back-face collapse, mid-motion clipping, torn skinning, off-axis wheel tumbling, or truncated actions---and reveals that longer trajectories rarely repair corrupted scenes, while geometry nodes and rigging remain major bottlenecks across frontier LLMs.
\end{abstract}

\section{Introduction}

\begin{figure}[t!]
  \centering
  \includegraphics[width=0.98\columnwidth]{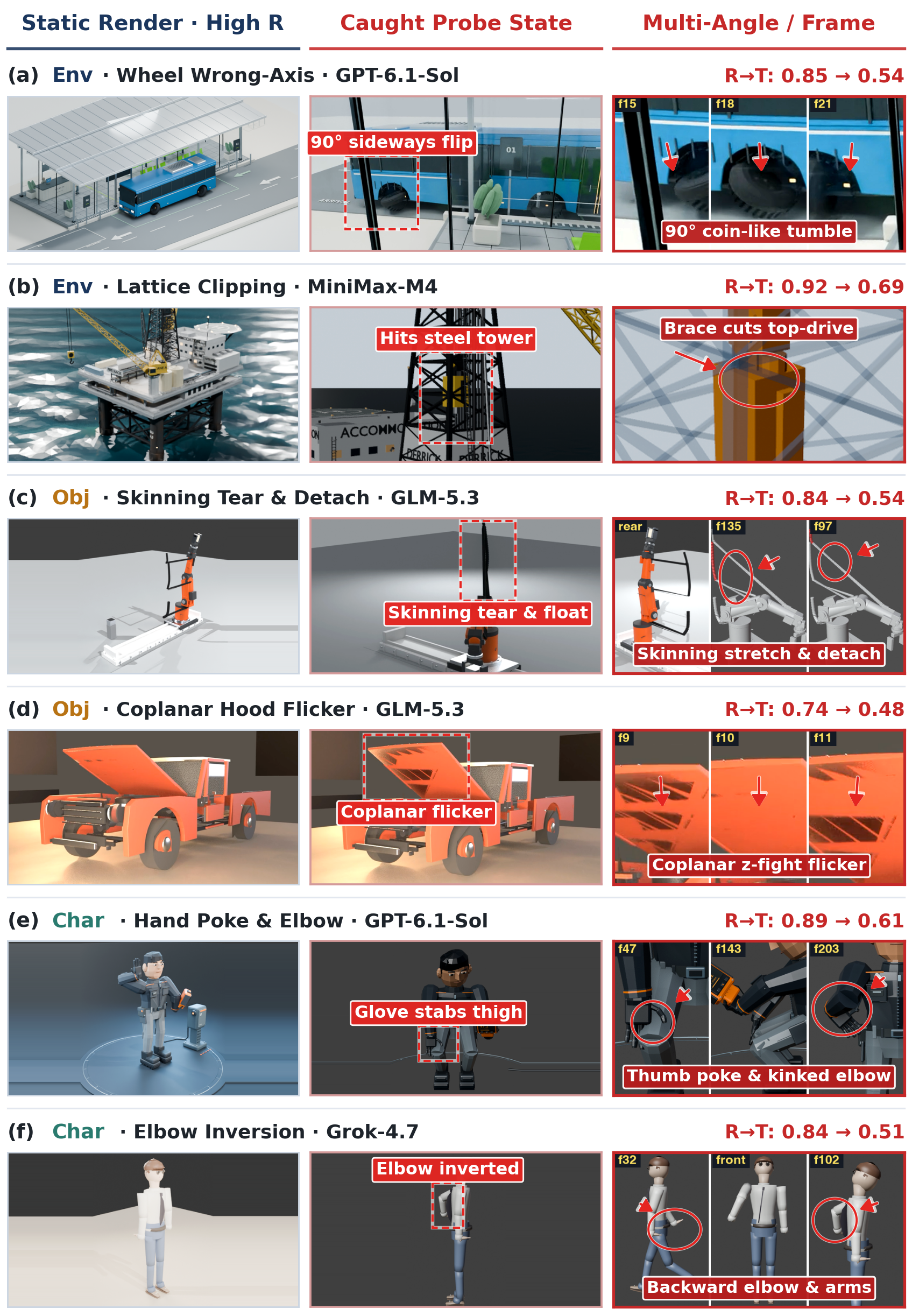}
  \caption{Six visually plausible MoMoBench deliveries caught by specialized probes across all three domains, two per domain, where high base quality scores $R$ drop sharply to final scores $T$ after defect penalties as defined in \cref{sec:verifier}. Left: static render; middle: caught state; right: multi-angle/frame proof: (a) 90$^\circ$ off-axis bus wheel tumbling, (b) top-drive piercing steel braces, (c) mis-skinned KUKA hoses stretching and floating, (d) coplanar hood z-fight flicker, (e) hand poking the thigh with a twisted elbow, and (f) a backward-bending right elbow.}
  \label{fig:failures}
  \vspace{-4pt}
\end{figure}

Tool-using LLMs can now write Blender Python scripts, render intermediate views, and iteratively construct detailed 3D scenes from text descriptions alone. From a curated camera angle, the outputs of top-tier LLMs often look close to studio-grade assets. When those same files are opened in Blender and played across their animation timelines, however, a wide gap appears between static visual polish and real usability. Scenes that look clean from the front frequently hide collapsed back-face meshes, torn skeletal skinning, limbs passing through solid bodies, wheels rotating on the wrong axis, or animations that stall halfway through a requested motion, as illustrated in \cref{fig:failures}.

Current 3D benchmarks rarely catch these failures. Most prior evaluations judge static multi-view images or compute geometric similarity against a single reference mesh \citep{gao20263dcodebench,gu2025blendergym,yin2026blenderbench}. Because open-ended 3D creation has no unique ground-truth geometry, reference-mesh metrics do not apply cleanly, while static render scoring cannot tell whether a rig deforms cleanly over time, whether fine-grained physical contacts hold across frames, or whether a submitted video matches the underlying project timeline. Moreover, naive automated rendering easily misgrades valid assets: fixed exterior cameras fail inside enclosed rooms or behind outer shells, oversized sky domes shrink the subject in frame, and uniform offline renderers break real-time toon shaders.

To address these limitations, we introduce MoMoBench, a benchmark comprised of end-to-end tasks paired with a multi-layer verifier for evaluating LLMs' capability to build animated 3D Blender projects from natural-language briefs. Curated from a large pool of real-world 3D production briefs, MoMoBench provides 303 natural-language tasks evenly distributed across 101 fine-grained categories with 3 complementary tasks per category, accompanied by 14,064 task-specific rubrics. Our multi-layer verifier operates strictly on submitted deliverables---the native \emph{final.blend} file, external dependencies, and animated video---without using execution traces or reference meshes. Rather than comparing against one canonical mesh, every rubric is anchored to a specific, testable requirement in the task brief and verified through deterministic scene-graph queries, 15 specialized geometric and kinematic probes, and 5-vote visual judging, as detailed in \cref{sec:rubrics,sec:verifier}. The verifier separates terminal-state static auditing from sequential timeline playback, applies adaptive rendering to eliminate camera and shader bias, and pairs six continuous quality layers with multiplicative penalties so that severe geometric or motion defects cannot be masked by static visual polish.

We calibrate our verifier through a blind study of 5,292 human annotator votes over paired animation videos and interactive 360$^\circ$ 3D models, and evaluate 15 frontier models with dedicated agent harnesses across 4,545 deliveries. Our results show that basic mesh validity is largely solved, yet 70.7\% of deliveries still exhibit concrete defects such as broken back-face geometry, mid-motion clipping, torn skin weights, or truncated actions. We also observe that spending more interaction turns does not reliably repair corrupted scenes---even within top-tier LLMs, long trajectories correlate with lower scores and higher defect rates---and that procedural geometry nodes and skeletal rigging stand out as the clearest obstacles to reliable LLM-driven 3D creation.

In summary, this paper makes three contributions:
\begin{enumerate}
  \item We construct MoMoBench, a macro-balanced benchmark comprised of 303 end-to-end real-world 3D modeling and animation tasks across 101 fine-grained categories with 14,064 task-specific rubrics covering geometry, scene structure, rigging, diverse full-timeline motion, and video delivery.
  \item We design a deliverable-only multi-layer verifier combining dual-copy static and timeline inspection, adaptive multi-view rendering, 15 specialized geometric and kinematic probes, and layered scoring with multiplicative defect penalties, calibrated against 5,292 blind human annotator votes at 81.8\% pairwise agreement and 0.911 ROC-AUC.
  \item We evaluate 15 frontier models with dedicated agent harnesses across 4,545 deliveries and demonstrate how our fine-grained rubrics and diagnostic probes pinpoint actionable capability bottlenecks---from pervasive geometric and motion defects and long-horizon degradation to geometry nodes and character rigging---providing scalable feedback for targeted LLM and harness iteration.
\end{enumerate}

\begin{figure*}[t]
  \centering
  \includegraphics[width=0.98\textwidth]{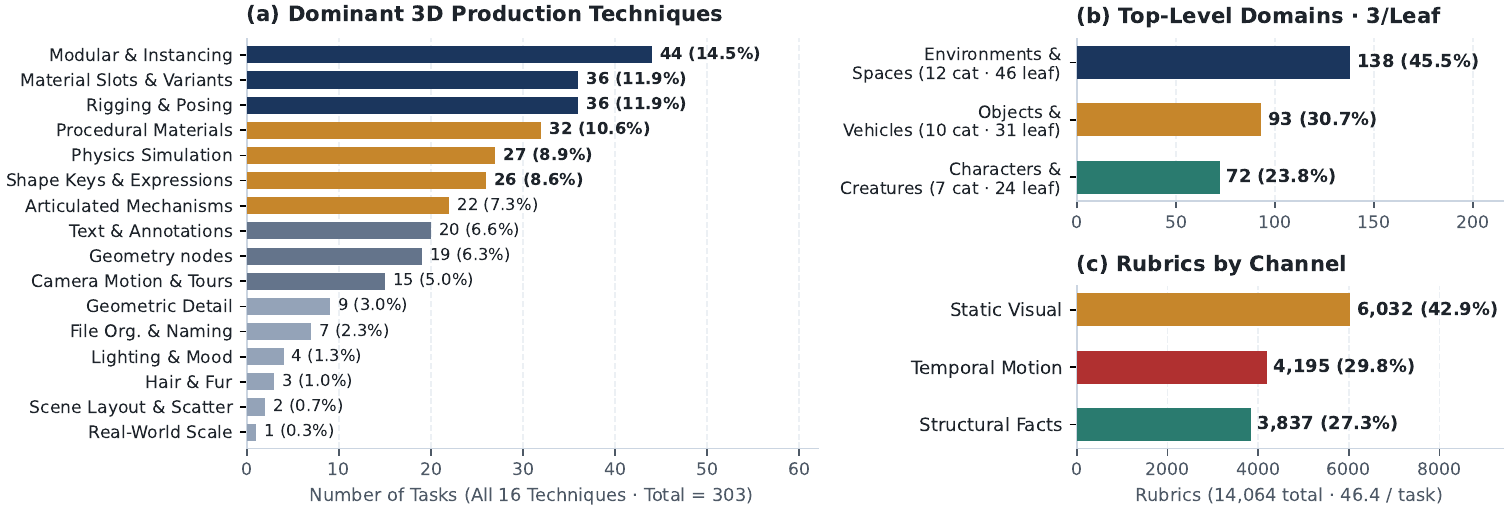}
  \caption{Dataset composition and rubrics in MoMoBench: (a) all 16 dominant 3D production techniques across all 303 tasks; (b) balanced coverage across 3 domains and 101 leaf classes at 3 tasks per leaf; and (c) distribution of the 14,064 rubrics across static visual, temporal motion, and structural fact channels.}
  \label{fig:dataset}
  \vspace{-4pt}
\end{figure*}

\section{Benchmark Design and Dataset Construction}

\subsection{Task Formulation and Execution Environment}
\begin{figure}[t]
  \centering
  \includegraphics[width=0.90\columnwidth]{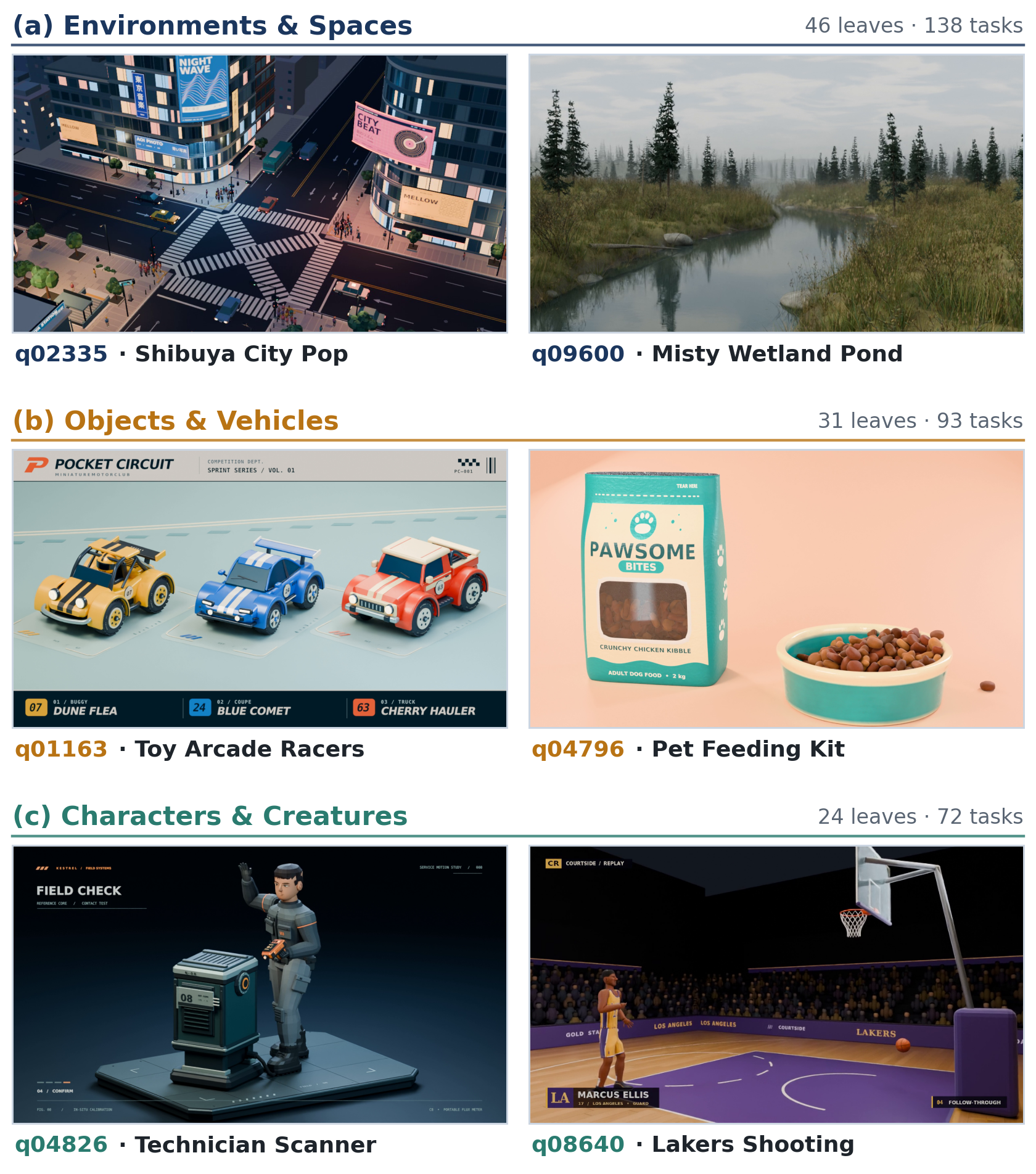}
  \caption{Six sample deliverables from MoMoBench arranged one domain per row: Environments \& Spaces, Objects \& Vehicles, and Characters \& Creatures. Each task requires both a native \emph{final.blend} project and an animated showcase video.}
  \label{fig:teaser}
  \vspace{-4pt}
\end{figure}
Each MoMoBench task models an end-to-end 3D production assignment inside an isolated Blender 5.0.1 environment. Given a natural-language task brief $q$ and a 10-hour wall-clock budget, an evaluated LLM interacts with the workspace through its agent harness via code execution, file inspection, and test rendering over a multi-turn trajectory $\tau = \{(a_t, o_t)\}_{t=1}^K$ to produce a standalone deliverable package:
\begin{equation}
  \mathcal{P} = \langle G,\; \Phi,\; V,\; \mathcal{D} \rangle,
\end{equation}
where $G$ denotes the native scene graph in \emph{final.blend}, $\Phi$ denotes its full-timeline animation and physics state, $V$ is the rendered \texttt{.mp4} showcase video, and $\mathcal{D}$ holds any required external textures or requested exports.

Evaluation depends solely on $\mathcal{P}$ and never reads execution trajectories, logs, or agent self-reports. All textures and animation data must be self-contained inside $\mathcal{P}$ so that the project opens and plays cleanly in a fresh container.

\subsection{Taxonomy and Balanced Task Selection}
Real-world 3D production requests are heavily skewed toward simple props and static architectural scenes. To avoid letting easy high-frequency categories dominate overall scores, we organized a large curated pool of real-world 3D briefs into a three-level taxonomy of 3 top-level domains, 29 mid-level categories, and 101 leaf classes---Environments \& Spaces with 12 categories and 46 leaves, Objects \& Vehicles with 10 categories and 31 leaves, and Characters \& Creatures with 7 categories and 24 leaves, summarized in \cref{fig:dataset}(b), with representative deliverables shown in \cref{fig:teaser}. Human curators selected exactly 3 complementary tasks per leaf class for 303 tasks in total: one focused on static form and shading, one on modular scene organization and parameterized assets, and one on rigging, articulated mechanisms, or physical motion. Because every leaf contains exactly 3 tasks, the unweighted 303-task mean equals the exact macro-average over all 101 categories.

\subsection{Brief Rewriting and Task Rubrics}
\label{sec:rubrics}
Raw production prompts often contain tutorial-like instructions, explicit modifier names, or grading hints. We manually rewrote every selected brief into a clean, self-contained specification and ran feasibility checks to remove implementation shortcuts while preserving realistic creative and engineering requirements, pairing each task with a dedicated rubric set.

Each task has 37 to 51 atomic, binary-verifiable rubrics---46.4 on average and 14,064 in total. Without assuming a reference mesh, rubric authoring follows three steps: brief-anchored decomposition, modality-matched routing, and anti-leakage auditing. First, every rubric maps to an explicit specification in the rewritten brief so any valid solution passes. Second, in \cref{fig:dataset}(c), rubrics route to the best channel: 3,837 structural fact checks queried directly on the Blender scene graph $G$ for parts, hierarchy, materials, parameters, and rigs; 6,032 static visual checks on controlled multi-view renders and closeups for form and shading; and 4,195 temporal motion checks over normalized timeline windows in $\Phi$ for action beats, trajectories, mechanisms, and dynamics. Third, rubrics pass schema validation plus 860 human double-checked bindings and remain strictly held out during testing.

\begin{figure*}[t]
  \centering
  \includegraphics[width=1.0\textwidth]{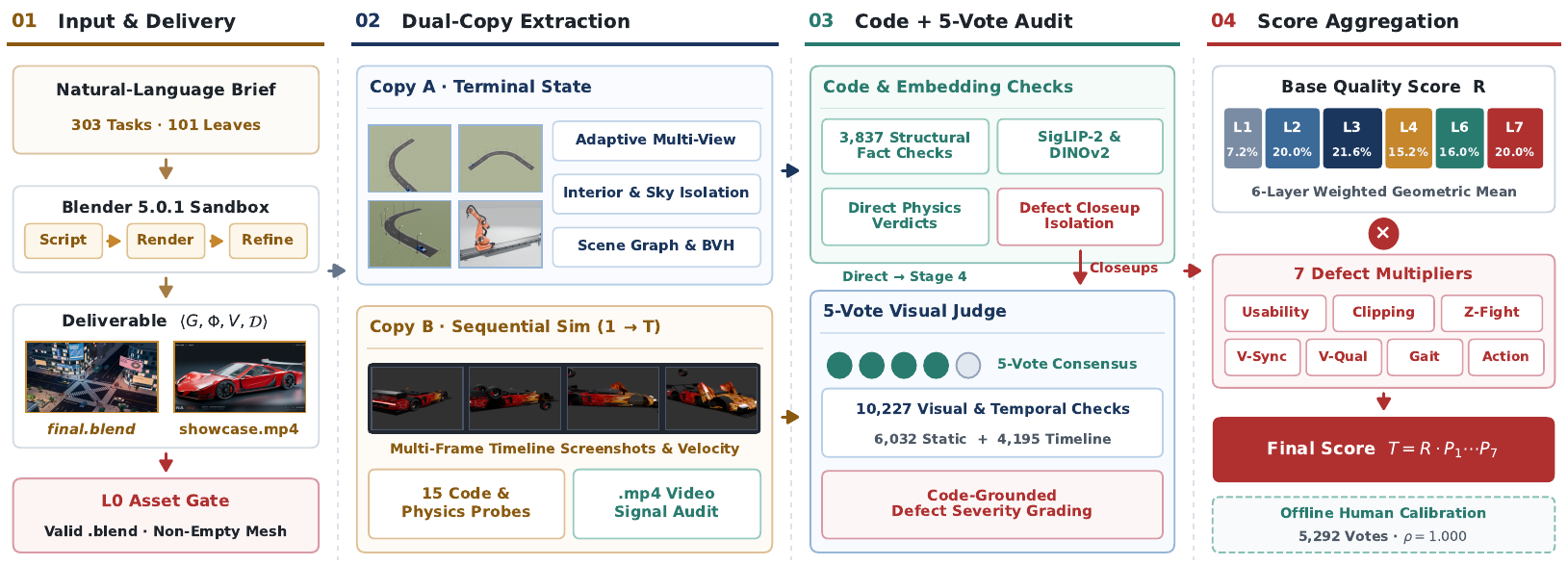}
  \caption{MoMoBench four-stage multi-layer verifier. Deliverables pass a basic validity gate (L0) and split into terminal-state and sequential simulation copies, routing deterministic code/embedding checks and isolated closeups into 5-vote visual audits before aggregating six quality layers and seven defect multipliers into $T$; dashed footer notes separate offline human calibration.}
  \label{fig:arch}
  \vspace{-4pt}
\end{figure*}

\section{Multi-Layer Verifier and Scoring}
\label{sec:verifier}

Evaluating open-ended 3D deliverables without a reference mesh requires solving three practical difficulties: saved frames often differ from the animated end state, fixed cameras misrepresent interior or heavily occluded scenes, and multi-frame screenshots alone cannot reliably expose fine-grained geometric and physical errors. \cref{fig:arch} illustrates our four-stage multi-layer verifier, with full thresholds and probe specifications in \cref{app:probes}.

\subsection{Dual-Copy Inspection and Adaptive Rendering}
Every submission first passes a basic asset validity gate (L0) verifying that \emph{final.blend} opens cleanly in headless Blender and contains valid non-degenerate geometry; broken files score 0, while infrastructure errors are flagged as unscored rather than averaged into model results. Valid submissions then split into two read-only copies: a \textbf{terminal-state copy} stepped to the final frame for structural audits, multi-view rendering, and static overlap checks, and an \textbf{unedited timeline copy} simulated sequentially from frame 1 so cloth, rigid-body, and particle dynamics behave faithfully.

Four evidence streams run on these two copies. First, programmatic scene-graph and bounding-volume-hierarchy (BVH) raycast audits measure mesh hygiene, material organization, exposed geometry nodes parameters, contact support, metric scale, and native exposure, supplying objective measurements alongside renders to ground spatial visual grading. Second, an adaptive multi-view renderer captures oblique views, closeups, and native-camera views while handling real-world edge cases---switching to EEVEE when toon-only shaders are present, retrying blank frames, isolating oversized sky domes or backdrops, moving cameras indoors when exterior visibility is obstructed, and hiding outer geometry to re-verify occluded interior parts. Third, chunked long-text SigLIP-2 \citep{tschannen2025siglip2} and cross-view DINOv2 \citep{oquab2024dinov2} provide reference-free semantic coverage and multi-view consistency signals normalized against calibrated intervals. Fourth, sampled multi-frame timeline screenshots are paired with per-actor velocity curves, local frame densification whenever a brief action is missed on the initial pass, and independent \texttt{.mp4} sampling to check video-to-timeline consistency and duration coverage.

\subsection{Physical Probes and Multi-Vote Judging}
VLM-only judging over 2D screenshots suffers from depth ambiguity, occlusion, and frame aliasing, routinely missing sub-millimeter clipping, skin stretching, off-axis wheel roll, zero-thickness walls, and brief flicker---allowing 21.3\% of severe defects to score above 0.70 without probe-backed gating, as detailed in \cref{sec:calibration} and \cref{app:probes}. MoMoBench therefore pairs deterministic 3D code probes with targeted visual confirmation across 15 specialized probes in five families: animation clipping and hand penetration, rigging and anatomical pose, mechanical motion and wall thickness, velocity-based action completion, and temporal or video artifacts including Immerkaer noise estimation \citep{immerkaer1996fast}.

When geometric truth is unambiguous---such as wheel roll ratios, bidirectional wall thickness, or extreme rest-to-pose edge stretching---code decides directly. When context matters, code locates the worst frames and object pairs and renders isolated closeups for visual confirmation. Because single-call visual judging exhibits noticeable variance, all subjective visual checks and severity ratings use 5-vote aggregation---majority vote for binary checks, mean for 0--4 craft ratings, and median for defect severity---alongside a five-level semantic name matcher for structural checks.

\subsection{Layered Quality Score and Defect Multipliers}
We group continuous quality into six layers: L1 Geometry at 7.2\%, L2 Visual at 20.0\%, L3 Compliance at 21.6\%, L4 Scene Structure at 15.2\%, L6 Space \& Craft at 16.0\%, and L7 Motion \& Video at 20.0\%, while L0 acts as the asset gate and L5 logs runtime only. Within each layer $l$, applicable sub-metrics combine by weighted arithmetic mean $S_l$; across layers, a weighted geometric mean produces the base quality score:
\begin{equation}
  R = \exp\!\left(\frac{\sum_{l \in \mathcal{A}} \lambda_l \log\max(S_l,\, 0.05)}{\sum_{l \in \mathcal{A}} \lambda_l}\right).
\end{equation}
The final score multiplies $R$ by seven family-merged defect factors, taking the worst severity within each family to avoid double-counting:
\begin{equation}
  T = R \cdot P_{\text{use}} \cdot P_{\text{clip}} \cdot P_{\text{act}} \cdot P_{\text{zf/fl}} \cdot P_{\text{vid}} \cdot P_{\text{vq}} \cdot P_{\text{gait}}.
\end{equation}
Separating defect penalties from $R$ reflects how 3D deliverables are reviewed in practice: continuous layers measure brief coverage and visual quality, whereas broken back-face geometry, mid-motion limb clipping, severe skin tearing, or mismatched videos cause rejection regardless of lighting polish. Averaging such failures into one layer would dilute severe defects to a few points; we term $T/R$ \emph{score retention}. Full weights, severity mappings, and ablations appear in \cref{app:scoring}.

\subsection{Calibration}
\label{sec:calibration}
\begin{figure}[t]
  \centering
  \includegraphics[width=0.88\columnwidth]{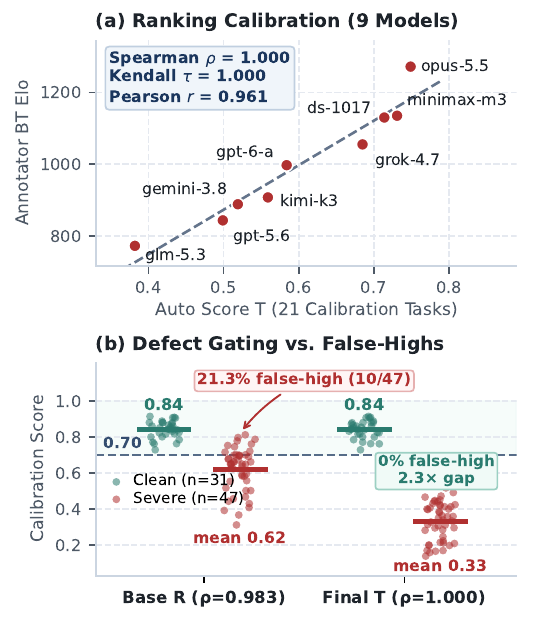}
  \caption{Calibration study over 189 deliveries and 5,292 human annotator votes: (a) MoMoBench model scores versus annotator Bradley-Terry Elo at $\rho = 1.000$ and $r = 0.961$; (b) clean versus severe-defect score distributions showing that multiplicative defect gating eliminates all 21.3\% false-high severe defects above 0.70 and widens separation $2.3\times$.}
  \label{fig:alignment}
  \vspace{-6pt}
\end{figure}
To calibrate our multi-layer verifier against human judgment, we conducted a blind pairwise study on a stratified 21-task subset---8 Objects, 8 Environments, and 5 Characters with at most one task per leaf---spanning 9 historical models, 189 deliveries, and 756 anonymous pairs. Our web interface displays each submission's animation video alongside an interactive 360$^\circ$ 3D mesh (GLB) exported from \emph{final.blend}. Inspecting both modalities simultaneously lets annotators rotate around every mesh to catch back-face collapse, floating supports, and mid-motion limb penetration that static screenshots obscure. Seven human annotators rated every pair for 5,292 total votes across four choices---A better, Tie, Both-Bad, and B better---following a shared rubric hierarchy that prioritizes severe geometric or kinematic defects ahead of brief coverage, proportion, shading, and motion fluency.

Annotators achieved strong inter-rater consistency on sided votes, with mean pairwise Cohen's $\kappa = 0.783$ at 95\% CI $[0.752, 0.813]$, Fleiss' $\kappa = 0.866$, zero directional conflict on 76.2\% of pairs, and an annotator-annotator agreement ceiling of 95.9\%. Fitting global human rankings via a Bradley-Terry model \citep{bradley1952rank,chiang2024chatbot} scaled to mean Elo 1000, our default \textbf{DeepSeek-V4.1-Flash-1017 5-Vote} verifier recovers the exact model ordering with zero inversions at $\rho = 1.000$, $\tau = 1.000$, and Pearson $r = 0.961$ in \cref{fig:alignment}(a), reaching 81.8\% pairwise agreement with ROC-AUC 0.911 across all 527 strict human-majority pairs---climbing to 92.0\% on all 137 unanimous 7:0 pairs and 96.8\% whenever $|\Delta| \ge 0.20$. Relative to an earlier 3-vote baseline without full adaptive capture and probes, 5-vote judging raises pairwise agreement by $+2.66$ percentage points and Elo correlation from 0.942 to 0.961, matching the costlier Claude Opus 5 1-Vote baseline at 83.9\% pairwise agreement and ROC-AUC 0.913 with no significant difference at McNemar $p = 0.289$.

Cross-judge auditing further confirms that MoMoBench rankings do not depend on a single visual judge family: DeepSeek-V4.1-Flash-1017 5-Vote and Claude Opus 5 1-Vote correlate at $r = 0.994$ and $\rho = 0.983$ at the model level and agree directly on 83.1\% of all pairs---rising to 97.6\% when $|\Delta| \ge 0.20$, with only 2.7\% hard opposing splits where $|\Delta| \ge 0.10$ on both verifiers, detailed in \cref{app:calib}. Moreover, errors on the 133 pairs involving DeepSeek-V4.1-Flash-1017 split symmetrically at 15 over- versus 15 underestimations, ruling out self-judge bias \citep{zheng2023judging}. On the absolute quality scale comparing base quality score $R$ against defect-penalized final score $T$, Human-Tie pairs average $T = 0.771$ versus $T = 0.466$ for Both-Bad pairs, and \cref{fig:alignment}(b) confirms that multiplicative defect gating eliminates all 21.3\% false-high severe defects from 10/47 down to 0/47 above 0.70, widens clean-versus-severe separation $2.3\times$ from 0.221 to 0.508, and restores $\rho = 1.000$.

\begin{table*}[t]
  \caption{Full 5-vote evaluation of 15 frontier models with dedicated agent harnesses across 303 tasks and 4,545 deliveries. Effort indicates configured reasoning effort---\texttt{xhigh}, \texttt{max}, or \texttt{default}; Final $T$ includes 10,000-resample 95\% bootstrap CIs; bold denotes column best; retention $T/R$ measures the share of base quality preserved after defect penalties. Horizontal rules group models into three empirical performance tiers: Tier 1 covers ranks 1--4, Tier 2 covers ranks 5--9, and Tier 3 covers ranks 10--15.}
  \label{tab:leaderboard}
  \centering
  \scriptsize
  \setlength{\tabcolsep}{2.2pt}
  \resizebox{\textwidth}{!}{%
  \begin{tabular}{@{}rllcrrrrrrrrrrr@{}}
    \toprule
    \textbf{\#} & \textbf{Model} & \textbf{Effort} & \textbf{Final $T \pm$ 95\% CI} & \textbf{Base $R$} & \textbf{$T/R$} & \textbf{L1} & \textbf{L2} & \textbf{L3} & \textbf{L4} & \textbf{L6} & \textbf{L7} & \textbf{Env} & \textbf{Obj} & \textbf{Char} \\
    \midrule
    1 & GPT-6.2-Astra & xhigh & \textbf{0.7602} $\pm$ .0154 & 0.8369 & \textbf{90.8\%} & 0.850 & \textbf{0.714} & 0.908 & 0.893 & 0.891 & 0.846 & 0.7518 & \textbf{0.7693} & 0.7645 \\
    2 & GPT-6.2-Sol & xhigh & 0.7572 $\pm$ .0159 & \textbf{0.8438} & 89.7\% & 0.872 & 0.704 & 0.914 & 0.911 & \textbf{0.896} & \textbf{0.856} & 0.7468 & 0.7488 & \textbf{0.7880} \\
    3 & GPT-6.1-Sol & xhigh & 0.7460 $\pm$ .0162 & 0.8418 & 88.6\% & 0.899 & 0.703 & 0.919 & 0.913 & 0.889 & 0.832 & \textbf{0.7572} & 0.7222 & 0.7551 \\
    4 & Claude Opus 5.5 & xhigh & 0.7411 $\pm$ .0168 & 0.8311 & 89.2\% & 0.878 & 0.682 & 0.907 & 0.910 & 0.874 & 0.846 & 0.7336 & 0.7327 & 0.7664 \\
    \midrule
    5 & DeepSeek-V4.1-Flash-1214 & max & 0.7260 $\pm$ .0164 & 0.8341 & 87.0\% & 0.885 & 0.689 & \textbf{0.920} & \textbf{0.925} & 0.877 & 0.820 & 0.7404 & 0.7026 & 0.7285 \\
    6 & MiniMax-M4 & max & 0.7175 $\pm$ .0178 & 0.8203 & 87.5\% & 0.853 & 0.678 & 0.908 & 0.894 & 0.877 & 0.830 & 0.7065 & 0.7124 & 0.7451 \\
    7 & Hy4 & max & 0.7071 $\pm$ .0167 & 0.8262 & 85.6\% & 0.897 & 0.686 & 0.917 & 0.897 & 0.841 & 0.832 & 0.7152 & 0.7019 & 0.6985 \\
    8 & DeepSeek-V4.1-Flash-1017 & max & 0.6973 $\pm$ .0182 & 0.8240 & 84.6\% & 0.892 & 0.672 & 0.907 & 0.912 & 0.861 & 0.826 & 0.7098 & 0.6793 & 0.6964 \\
    9 & ERNIE-5.5-Flash-Preview & max & 0.6959 $\pm$ .0172 & 0.8129 & 85.6\% & 0.878 & 0.677 & 0.902 & 0.885 & 0.848 & 0.813 & 0.6878 & 0.6775 & 0.7352 \\
    \midrule
    10 & MiMo-V2.6-Flash & max & 0.6563 $\pm$ .0180 & 0.7927 & 82.8\% & 0.889 & 0.646 & 0.886 & 0.860 & 0.787 & 0.826 & 0.6849 & 0.6490 & 0.6109 \\
    11 & GLM-5.3-Flash & max & 0.6376 $\pm$ .0169 & 0.7771 & 82.0\% & 0.895 & 0.634 & 0.867 & 0.863 & 0.754 & 0.800 & 0.6555 & 0.6263 & 0.6178 \\
    12 & Grok-4.7 & max & 0.6076 $\pm$ .0183 & 0.7740 & 78.5\% & 0.899 & 0.622 & 0.869 & 0.876 & 0.740 & 0.798 & 0.6603 & 0.5721 & 0.5525 \\
    13 & Kimi-K3 & default & 0.5980 $\pm$ .0173 & 0.7598 & 78.7\% & \textbf{0.899} & 0.608 & 0.849 & 0.870 & 0.740 & 0.776 & 0.6144 & 0.6018 & 0.5616 \\
    14 & GLM-5.3 & max & 0.5893 $\pm$ .0192 & 0.7452 & 79.1\% & 0.889 & 0.580 & 0.831 & 0.861 & 0.717 & 0.792 & 0.6211 & 0.5801 & 0.5401 \\
    15 & Gemini-3.8-Flash & max & 0.5583 $\pm$ .0197 & 0.7284 & 76.6\% & 0.872 & 0.574 & 0.820 & 0.853 & 0.697 & 0.752 & 0.5932 & 0.5562 & 0.4941 \\
    \bottomrule
  \end{tabular}}
\end{table*}

\begin{figure*}[t]
  \centering
  \includegraphics[width=1.0\textwidth]{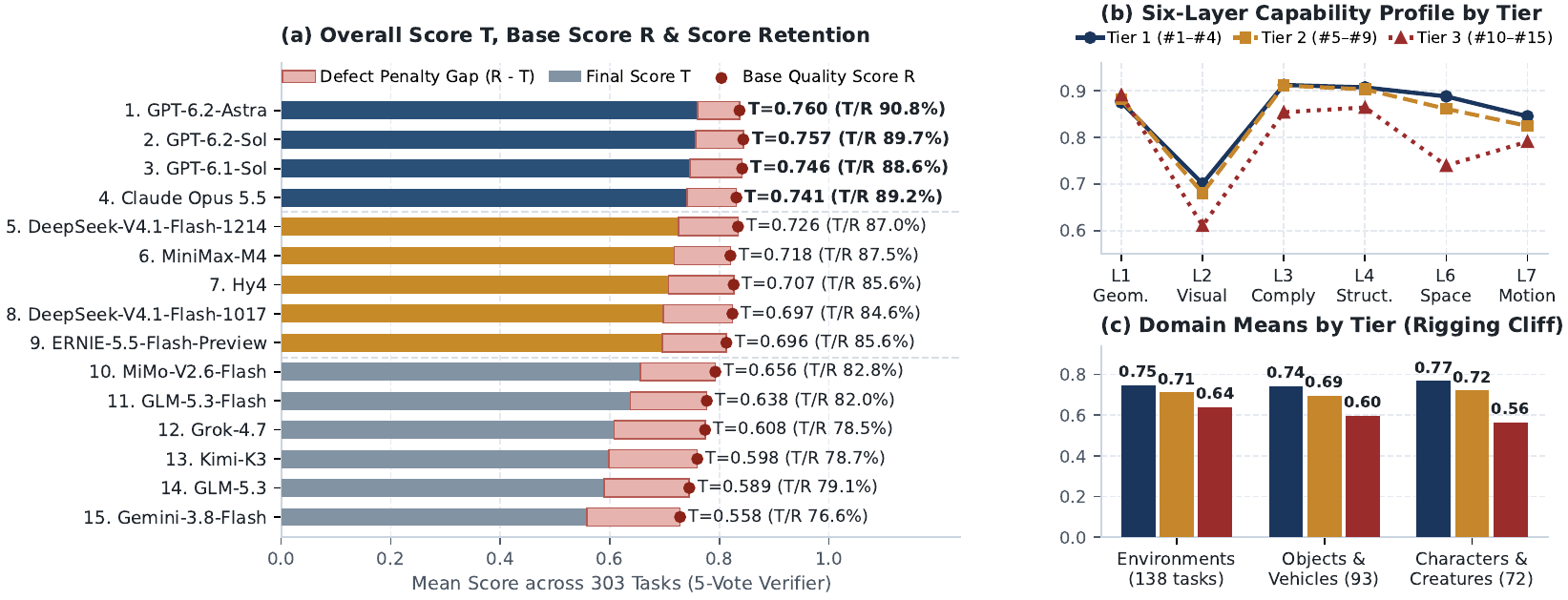}
  \caption{Performance across 15 frontier LLMs and 4,545 deliveries: (a) final score $T$, base score $R$, and defect penalty gaps; (b) six-layer profiles by tier---Tier 1 for \#1--\#4, Tier 2 for \#5--\#9, Tier 3 for \#10--\#15---showing L1 saturation versus wide spreads on L6, L2, and L7; (c) domain means revealing a sharp Tier-3 drop on Characters \& Creatures.}
  \label{fig:leaderboard}
  \vspace{-4pt}
\end{figure*}

\section{Experiments and Analysis}

\subsection{Experimental Setup}
We evaluate 15 frontier models with dedicated agent harnesses across all 303 tasks, collecting 4,545 valid deliveries in isolated Blender 5.0.1 containers under a 10-hour per-task limit. Every model passes the L0 gate on all 303 tasks, running under a first-party CLI when available---Codex, Claude Code, DeepSeek's native CLI (DSH), and Kimi CLI---and standardized Claude Code otherwise, with each model configured at its maximum supported reasoning effort of \texttt{xhigh}, \texttt{max}, or \texttt{default}, as listed in \cref{tab:leaderboard} and \cref{app:scaling}. All reported scores use our default DeepSeek-V4.1-Flash-1017 5-Vote verifier with zero missing entries.

\subsection{Overall Performance}
\begin{figure*}[t]
  \centering
  \includegraphics[width=1.0\textwidth]{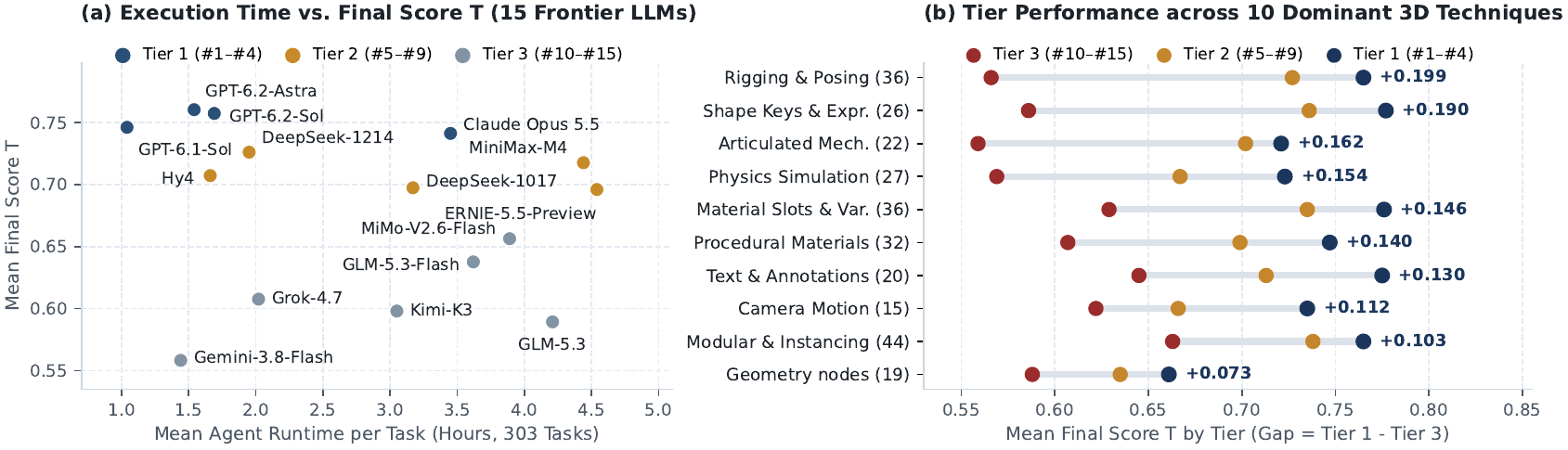}
  \caption{Diagnostic analysis across 4,545 deliveries: (a) mean runtime per task versus final score $T$ across all 15 frontier LLMs, showing that longer runtimes do not yield higher scores; (b) empirical tier performance across Tier 1 for \#1--\#4, Tier 2 for \#5--\#9, and Tier 3 for \#10--\#15 over the ten most frequent 3D production techniques.}
  \label{fig:scaling}
  \vspace{-9pt}
\end{figure*}
\cref{tab:leaderboard} and \cref{fig:leaderboard} summarize 303-task performance across all 15 frontier LLMs, spanning a 0.2019 range from 0.5583 to 0.7602. For group-level diagnostic analysis throughout this section, we partition the leaderboard by natural score gaps, marked by horizontal rules in \cref{tab:leaderboard}, into three empirical performance tiers: \textbf{Tier 1} spanning ranks 1--4 at $T = 0.7411$--$0.7602$, \textbf{Tier 2} spanning ranks 5--9 at $T = 0.6959$--$0.7260$, and \textbf{Tier 3} spanning ranks 10--15 at $T = 0.5583$--$0.6563$. Paired 10,000-resample bootstrap tests confirm a statistically significant Tier-2--Tier-3 gap of $+0.0396$ at $p = 0.0005$, whereas the top Tier-2 checkpoint narrows the gap to Tier 1 to 0.0151 at $p = 0.153$.

\subsection{Key Diagnostic Findings}

To distill actionable insights from all 4,545 deliveries, we organize our diagnostic analysis into four core findings.

\paragraph{Finding 1: Basic mesh validity saturates, while spatial craft, visual fidelity, motion, and score retention drive tier separation.}
As shown in \cref{fig:leaderboard}(b), L1 Geometry sits tightly within 0.850--0.899 across all 15 frontier LLMs, and even the lowest-ranked model reaches 0.820 on L3 Compliance and 0.853 on L4 Scene Structure. Generating syntactically valid meshes and checklist parts is no longer the primary discriminator. Instead, cross-model spread widens sharply to 0.199 on L6 Space \& Craft, 0.140 on L2 Visual, and 0.104 on L7 Motion \& Video, compounded by score retention $T/R$ falling over 14 percentage points from 90.8\% in Tier 1 to 76.6\% in Tier 3.

\paragraph{Finding 2: Convincing static renders mask pervasive geometric and kinematic defects across all three domains.}
Across all 4,545 deliveries, 70.7\% trigger at least one defect penalty, ranging from 47.9\% for rank-1 GPT-6.2-Astra to 88.4\% for rank-15 Gemini-3.8-Flash in \cref{app:defects}. Overall usability failures---unrecognizable assets, detached parts, severe skin tears, or blackout frames---lead at 42.9\%, followed by incomplete actions at 25.1\% and mid-motion clipping at 24.7\%; coplanar z-fighting or flicker affects 11.3\%, video quality 5.0\%, gait or pose 3.2\%, and video sync 1.2\%. Returning to \cref{fig:failures}, six high-$R$ deliveries illustrate how specialized probes expose flaws invisible to static renders: in Environments \& Spaces, GPT-6.1-Sol renders a clean bus station at $R{=}0.848$, yet our wheel-axis probe catches all eight tires tumbling 90$^\circ$ off-axis over 19.1\,m to drop $T$ to 0.540, while on an offshore drilling rig MiniMax-M4 scores $R{=}0.918$ before differential animation clipping isolates the top-drive slicing steel braces at frame 146 to cut $T$ to 0.689. In Objects \& Vehicles, GLM-5.3's skinning error on a KUKA robotic arm leaves unweighted hoses stretched and floating mid-air, dropping $0.841 \rightarrow 0.536$, and on a pickup truck coplanar flicker detection catches dark z-fighting stripes flashing across the hood over frames 9--11, dropping $0.744 \rightarrow 0.475$. In Characters \& Creatures, three-ray hand checks catch five knuckles piercing GPT-6.1-Sol's technician thigh and sleeve alongside a twisted elbow, dropping $0.886 \rightarrow 0.612$, and joint-angle screening flags Grok-4.7's courier right elbow bending backward at frame 102, dropping $0.841 \rightarrow 0.514$.

\paragraph{Finding 3: Longer interaction trajectories fail to repair corrupted 3D states---even within top-tier LLMs.}
Unlike coding or math benchmarks where extra turns steadily improve accuracy, \cref{fig:scaling}(a) and \cref{app:scaling} reveal the opposite trend on MoMoBench. The highest-scoring models finish tasks in 1.04--1.69 hours and 104--136 median messages with the highest score retention, whereas runs lasting 3.6--4.5 hours and 480--874 median messages score consistently lower. Crucially, this holds \emph{within the same capability tier}: among Tier-1 runs alone, the 779 trajectories under 150 messages average $T = 0.761$ with a 51.9\% defect rate, whereas runs stretching to 300--499 messages drop to $T = 0.684$ with a 70.3\% defect rate; Tier 2 declines similarly from 0.751 under 300 messages to 0.679 at 500 or more messages. Once a model introduces broken transforms, bad skin weights, or nested clipping into a mutable Blender scene, patching scripts blindly from rendered screenshots rarely restores a clean state.

\begin{table}[b]
  \caption{Controlled 101/101 cross-harness ablation across one task per leaf class, correlating at $r = 0.992$ with the full 303-task board; full breakdown in \cref{app:harness}.}
  \label{tab:harness_summary}
  \centering
  \scriptsize
  \setlength{\tabcolsep}{3.5pt}
  \resizebox{\columnwidth}{!}{%
  \begin{tabular}{@{}llrrrr@{}}
    \toprule
    \textbf{Model} & \textbf{Harness} & \textbf{Final $T$} & \textbf{Base $R$} & \textbf{$T/R$} & \textbf{Def.} \\
    \midrule
    GPT-6.2-Astra & Codex (native) & \textbf{0.7817} & \textbf{0.8444} & \textbf{92.6\%} & \textbf{42.6\%} \\
    GPT-6.2-Astra & Claude Code & 0.7755 & 0.8400 & 92.3\% & 44.6\% \\
    \midrule
    DeepSeek-1017 & DSH (native) & 0.7291 & 0.8416 & 86.6\% & 65.3\% \\
    DeepSeek-1017 & Claude Code & 0.7372 & 0.8374 & 88.0\% & 64.4\% \\
    DeepSeek-1017 & Codex (non-native) & 0.6391 & 0.7900 & 80.9\% & 85.1\% \\
    \bottomrule
  \end{tabular}}
\end{table}

\begin{table*}[t]
  \caption{Comparison of MoMoBench with representative Blender, procedural 3D, and dynamic 4D benchmarks.}
  \label{tab:related}
  \centering
  \scriptsize
  \renewcommand{\arraystretch}{0.82}
  \setlength{\tabcolsep}{3.0pt}
  \resizebox{\textwidth}{!}{%
  \begin{tabular}{@{}lcccccc@{}}
    \toprule
    \textbf{Benchmark} & \textbf{Scope / Tasks} & \textbf{Input} & \textbf{Rubrics} & \textbf{3D Model, Code \& Render} & \textbf{Animation \& Physics} & \textbf{Human Calibration} \\
    \midrule
    BlenderLLM \citep{du2024blenderllm} & CAD scripts & Text & --- & Script / mesh checks & None & --- \\
    BlenderGym \citep{gu2025blendergym} & 245 scene edits & Text / Img & --- & Partial scene edits & None & Small study \\
    BlenderBench \citep{yin2026blenderbench} & 27 camera / edits & Text / Img & --- & Render / state check & None & --- \\
    BlenderFORGE \citep{guo2026blenderforge} & Reactive Blender edits & Text / Img & --- & Programmatic state & None & --- \\
    3DCodeBench \citep{gao20263dcodebench} & 212 procedural objects & Text / Img & --- & Mesh / geometry only & None & Elo arena \\
    4DBuildBench \citep{liu2026simworlds} & 50 dynamic scenes & Text & Yes & Scene state check & Short dynamics & --- \\
    PhysCodeBench \citep{xie2026physcodebench} & 200 physics scenes & Text & Yes & Sim code check & Physics sim video & --- \\
    BlenderWorld \citep{fang2026blenderworld} & 223 ref-to-3D tasks & T / I / V / Spec & 2,651 & Native .blend + Agent & 30 anim tasks & 147 pairs \\
    \midrule
    \textbf{MoMoBench (Ours)} & \textbf{303 tasks, 101 classes} & \textbf{Text} & \textbf{14,064} & \textbf{Code, mesh/rig \& adaptive multi-view audit} & \textbf{Full-timeline anim, 15 physical probes \& video sync} & \textbf{756 pairs, 5,292 votes} \\
    \bottomrule
  \end{tabular}}
  \vspace{-6pt}
\end{table*}

\paragraph{Finding 4: Character rigging drives the steepest cross-tier cliff, while geometry nodes bottleneck every tier.}
Across domains in \cref{fig:leaderboard}(c), Environments and Objects degrade gradually, whereas Characters \& Creatures drops nearly 0.30 points from 0.7880 in Tier 1 to 0.4941 in Tier 3. Across the ten most frequent production techniques in \cref{fig:scaling}(b) and \cref{app:scaling}, deformable and articulated tasks produce the widest Tier-1-to-Tier-3 gaps: $+0.199$ on Rigging \& Posing, $+0.190$ on Shape Keys \& Expressions, $+0.162$ on Articulated Mechanisms, and $+0.154$ on Physics Simulation, where Tier 3 triggers defects on 87--90\% of tasks. Meanwhile, \textbf{geometry nodes remain the hardest technique across all tiers}: even top-tier LLMs drop to 0.661---their lowest score among all ten techniques and 0.104 below Modular \& Instancing---with a 65.8\% defect rate, because programmatic node-graph construction demands strict typed-socket wiring and parameter binding that visual renders alone cannot easily debug.

\subsection{Ablations: Harness Control and Weight Stability}

On a macro-balanced 101-task subset of one per leaf class, \cref{tab:harness_summary} and \cref{app:harness} compare GPT-6.2-Astra and DeepSeek-V4.1-Flash-1017 across harnesses. Moving either model to Claude Code leaves scores invariant at $\Delta T = -0.0063$ and $+0.0081$, both $p > 0.59$, confirming Claude Code's cross-model generality, while shared Claude Code keeps the $+0.0383$ tier gap at $p = 0.023$, 66/35 wins. Forcing DeepSeek-V4.1-Flash-1017 into non-native Codex drops score by $-0.0899$ at $p < 0.0001$.

In \cref{app:scoring}, our six-layer geometric weighting outperforms arithmetic, equal-weight, and low-motion baselines in human calibration, while dropping spatial craft, motion, or visual quality hurts calibration or flips Rank 1. Across 1,000 random layer-weight perturbations up to $\pm 50\%$, the 15-model board maintains mean $\rho = 0.9996$, 100\% Rank-1 and tier stability, and zero human Elo inversions.

\section{Related Work}

\subsection{Blender-Based 3D Agents and Benchmarks}
Early Blender Python agents---3D-GPT \citep{sun20233dgpt}, SceneCraft \citep{hu2024scenecraft}, BlenderAlchemy \citep{huang2024blenderalchemy}, and BlenderLLM \citep{du2024blenderllm}---demonstrated code-driven Blender modeling. Dedicated benchmarks followed in \cref{tab:related}: BlenderGym \citep{gu2025blendergym} tests 245 scene edits, BlenderBench \citep{yin2026blenderbench} tests 27 multi-step camera edits, BlenderFORGE \citep{guo2026blenderforge} offers a reactive editing sandbox, and BlenderWorld \citep{fang2026blenderworld} evaluates 223 reference-guided tasks with 2,651 binary rubrics and dual judges. In contrast, MoMoBench evaluates LLMs on open-ended text briefs macro-balanced across 101 leaf classes, pairs 3D modeling with full-timeline animation via 15 physical probes, separates terminal inspection from sequential physics playback, and calibrates against 5,292 blind annotator votes on paired videos and 360$^\circ$ 3D models.

\subsection{Procedural 3D, CAD, and 4D Benchmarks}
Procedural 3D suites---3DCodeBench \citep{gao20263dcodebench}, 3DHarnessBench \citep{liu20263dharnessbench}, VoxelCodeBench \citep{zheng2026voxelcodebench}, Code-as-Room \citep{yang2026codeasroom}, and Nova3D \citep{noor2026nova3d}---target static scenes, while CADBench \citep{doris2026cadbench}, BenchCAD \citep{zhang2026benchcad}, and MUSE \citep{dong2026muse} verify mechanical B-Rep parts without rigging. Dynamic 4D suites---SceneActBench \citep{zhao2026sceneactbench}, 4DBuildBench \citep{liu2026simworlds}, PhysCodeBench \citep{xie2026physcodebench}, and WorldCoder-Bench \citep{lu2026worldcoderbench}---add motion without jointly auditing scene structure, skinning, kinematic defects, and video sync.

\section{Discussion, Limitations, and Conclusion}

\subsection{Implications for LLM-Based 3D Creation}
Three directions follow for LLM-driven 3D creation. First, since visual patching rarely fixes corrupted scenes in Finding 3, harnesses should pair incremental \emph{final.blend} rollback with linters checking back-faces, per-frame BVH overlap, joint limits, and skin stretch. Second, closing the cross-tier cliff requires training on skeletal weight painting, inverse kinematics, and action pacing over static polish. Third, overcoming the geometry nodes bottleneck in Finding 4 calls for typed-socket API wrappers that surface wiring errors deterministically.

\subsection{Limitations and Future Work}
MoMoBench targets text-driven 3D modeling and animation; multimodal inputs such as concept art, blueprints, or videos and probes for fluids, smoke, and VFX remain future work.

\subsection{Conclusion}
MoMoBench evaluates LLMs on building animated 3D Blender projects from text briefs via brief-grounded rubrics and 15 physical probes. Across 4,545 deliveries from 15 frontier models with dedicated harnesses, current LLMs produce convincing static renders, yet defect-free animated 3D delivery remains an open frontier.

\clearpage
\section*{AI Use Statement}
Large language models were used strictly as editing and coding assistants for manuscript polishing, LaTeX formatting, and plotting scripts during preparation of this paper. All benchmark design decisions, multi-layer verifier engineering, human annotation protocols, experiments, and statistical analyses were designed, verified, and audited by the authors, who take full responsibility for all content.

\section*{Impact Statement}
This paper presents a benchmark and multi-layer verifier aimed at improving the reliability, structural integrity, and physical accuracy of LLM-driven 3D modeling and animation. By emphasizing transparent error diagnostics and calibration against human judgment, MoMoBench supports safer and more inspectable 3D production workflows. We foresee no direct negative societal impacts beyond general dual-use considerations of automated digital content creation.

\bibliography{references}
\bibliographystyle{icml2027}

\newpage
\appendix
\onecolumn
\raggedbottom
\setlength{\intextsep}{8pt plus 2pt minus 2pt}

\section{Adaptive Capture Rules and 15 Specialized Defect Probes}
\label{app:probes}

To avoid false negatives caused by rigid camera or rendering assumptions, MoMoBench incorporates six capture rules: \textbf{shader-aware engine adaptation} switching from Cycles CPU to EEVEE when EEVEE-only toon nodes such as Shader-to-RGB are detected; \textbf{blank-frame retry ladders} catching clipping-plane or kilometer-scale floor misfires; \textbf{$5\times$ background isolation} framing the dense subject core while rendering oversized backdrop shells in dedicated aside views; \textbf{interior visibility switching} relocating cameras indoors when exterior ray visibility drops below 0.12; \textbf{occlusion-isolated closeup re-checks} hiding surrounding geometry to re-verify named interior or under-garment parts present in the scene graph; and \textbf{local 24-frame temporal window densification} re-rendering normalized action windows whenever a brief temporal rubric scores 0 on the initial 24-frame contact sheet.

\paragraph{Why Programmatic Probes Outperform VLM-Only Judging.}
Pixel-only VLM evaluation fails systematically on five 3D failure modes that require inspecting native geometry and timeline kinematics: depth-ambiguous internal clipping inside occluded limbs or joints, exact rest-to-pose edge stretching caused by missing skin weights, wheel-rotation axis errors masked by temporal aliasing across sampled frames, single-sided zero-thickness walls visually indistinguishable from solid parts, and short two-to-three frame coplanar z-fighting missed by coarse keyframes. Our calibration ablation in \cref{sec:calibration} quantifies this gap directly: without probe-grounded defect gating, 21.3\% of severe-defect deliveries score above 0.70 and clean-versus-severe separation shrinks to 0.221, whereas combining our 15 probes with adaptive capture eliminates every false-high severe defect, expands separation $2.3\times$ to 0.508, and improves pairwise human agreement by $+2.66$ percentage points and Elo correlation from 0.942 to 0.961 over an earlier VLM baseline without full probes. \cref{tab:app_probes} specifies all 15 geometric, physical, temporal, and video-signal defect probes integrated in MoMoBench.

\begin{table}[H]
  \caption{Complete specification of the 15 specialized defect probes in MoMoBench.}
  \label{tab:app_probes}
  \centering
  \footnotesize
  \setlength{\tabcolsep}{4pt}
  \begin{tabular}{@{}>{\raggedright\arraybackslash}p{2.2cm}>{\raggedright\arraybackslash}p{2.7cm}>{\raggedright\arraybackslash}p{6.8cm}>{\raggedright\arraybackslash}p{4.1cm}@{}}
    \toprule
    \textbf{Defect Family} & \textbf{Probe} & \textbf{Core Measurement Mechanism} & \textbf{Routing \& Penalty} \\
    \midrule
    \multirow{3}{*}{Clipping}
      & Differential Anim. Clipping & Scans up to 96 frames per actor; measures \emph{newly introduced} interpenetration depth after frame 1 to ignore intentional assembly nesting. & Top-3 worst pairs rendered as closeups for VLM grading $\to P_{\text{clip}}$. \\
      & 3-Ray Hand Poking & Casts 3 orthogonal parity rays from hand and finger vertices across 24 frames, where at least $2/3$ inside indicates penetration, to measure poke-in and poke-out ratios. & Deterministic rule $\to P_{\text{clip}}$ and overrides target checks. \\
      & Cloth Roof-Piercing & Tracks cloth anchor drift and ray intersections against overhead roofs and ceilings. & Isolated 4-view closeups for VLM confirmation $\to P_{\text{clip}}$. \\
    \midrule
    \multirow{4}{*}{Rigging \& Pose}
      & Rest-Pose Skin Stretch & Compares posed edge lengths against rest-pose or frame-1 lengths; flags $\ge 50\times$ stretch lasting $\ge 2$ frames. & Deterministic rule caps usability at $\le$ flawed via $P_{\text{use}}$. \\
      & Rigid Accessory Drift & Tracks unrigged frame-1 attached props such as helmets, shoes, and handhelds relative to the nearest skinned vertex. & Candidate closeups for VLM confirmation $\to P_{\text{use}}$. \\
      & Humanoid Joint Pose & Detects Mixamo, Rigify, and generic rigs; flags elbow or knee bends $>35^\circ$ deviating $>120^\circ$ from the anatomical axis across $\ge 3$ frames and $\ge 5\%$ of the timeline, or bidirectional bends $>45^\circ$. & Bidirectional rule-direct; others 4-view VLM closeup $\to P_{\text{use}}$. \\
      & Orientation \& Gait & Uses heel-to-toe horizontal foot vector versus displacement trajectory to detect backward walking or reversed head and gait. & Deterministic geometric rule $\to P_{\text{gait}}$. \\
    \midrule
    \multirow{3}{*}{Mechanisms}
      & Wheel Roll \& Steer & Compares per-frame wheel self-rotation against travel distance over radius and steering consistency, eliminating frame aliasing. & Deterministic rule directly replaces VLM L7 wheel checks. \\
      & Gripper Alignment & Measures finger midpoint distance and surface-normal angle to the workpiece during the jaw open and close window. & Deterministic rule overrides L7 gripper alignment checks. \\
      & Sheet Wall Thickness & Casts bidirectional normal rays for median wall thickness plus open-edge and Solidify checks to flag zero-thickness paper meshes. & Deterministic rule fails thickness rubrics on chunky targets. \\
    \midrule
    Action Compl.
      & Action Completion & Combines dense per-actor velocity timelines, active windows, terminal velocity ratios, and keyframe bounds to classify done, partial, or absent. & 5-vote ordinal median on partial actions $\to P_{\text{act}}$. \\
    \midrule
    \multirow{4}{*}{Temporal / Video}
      & Coplanar Z-Fight Scan & Detects same-facing overlapping polygons while excluding opposite-facing resting contacts. & Merged with flicker by worst severity $\to P_{\text{zf/fl}}$. \\
      & High-Freq. Flicker & Captures alternating luma jumps on downsampled video grids across frames. & Candidate strips vetted by VLM excluding water and VFX $\to P_{\text{zf/fl}}$. \\
      & Transient Darkening & Detects solid luma drops $\ge 18\%$ versus the $\pm 1.5$ s rolling median lasting $0.08$--$3$ s at 270 px short edge. & Candidate strips vetted by VLM $\to P_{\text{use}}$. \\
      & Immerkaer Video Noise & Compares 32 px high-pass Immerkaer noise against $4\times 4$ downsampled low-pass noise across 12 frames plus resolution check. & Deterministic signal score $\to P_{\text{vq}}$. \\
    \bottomrule
  \end{tabular}
\end{table}

\clearpage
\section{Six-Layer Quality Weights and Defect Factor Mapping}
\label{app:scoring}

\cref{tab:app_layers} and \cref{tab:app_factors} specify the exact sub-metric weights within each quality layer and the severity-to-multiplier mappings for all seven family-merged defect factors. Within rubric-graded streams (\texttt{L3\_script}, \texttt{L3\_image}, \texttt{L4\_dyn}, \texttt{L7\_checks}), individual rubrics carry 3/2/1 importance weights (core / major / detail), and any inapplicable sub-metric or layer is omitted with remaining weights renormalized rather than padded with 0 or 1.

\begin{table}[H]
  \caption{Six-layer quality structure, default raw weights summing to 1.25, and normalized layer shares.}
  \label{tab:app_layers}
  \centering
  \footnotesize
  \setlength{\tabcolsep}{4pt}
  \begin{tabular}{@{}>{\raggedright\arraybackslash}p{2.4cm}>{\raggedright\arraybackslash}p{5.8cm}rr>{\raggedright\arraybackslash}p{4.8cm}@{}}
    \toprule
    \textbf{Layer} & \textbf{Sub-Metrics \& Intra-Layer Weights} & \textbf{$\lambda_l$} & \textbf{Norm.} & \textbf{Primary Verification Scope} \\
    \midrule
    L1 Geometry & hygiene 0.02, closure 0.04, topo 0.09 & 0.09 & 7.2\% & Mesh hygiene, watertightness, manifold topology \\
    L2 Visual & sim 0.115, selfcon 0.025, aes 0.090, integrity 0.170 & 0.25 & 20.0\% & SigLIP-2 coverage, DINOv2 consistency, aesthetics, form \\
    L3 Compliance & script 0.120, image 0.230 & 0.27 & 21.6\% & Structural fact rubrics and static visual rubrics \\
    L4 Scene Structure & mat 0.050, org 0.0333, dyn 0.1667 & 0.19 & 15.2\% & Material slots and looks, naming, hierarchy, params, rig infra \\
    L6 Space \& Craft & support .12, layout .13, scale .12, lightmat .15, intent .20, style .08, craft .10, complete .10 & 0.20 & 16.0\% & Physical contact, layout, metric scale, shading, craft \\
    L7 Motion \& Video & 4D overall [motion .30, smooth .25, physical .20, follow .25], checks .67, camera .25 & 0.25 & 20.0\% & Motion realism, smoothness, causality, action beats, framing \\
    \bottomrule
  \end{tabular}
\end{table}

\vspace{-4pt}
\begin{table}[H]
  \caption{Seven family-merged multiplicative defect factors and severity tier mappings.}
  \label{tab:app_factors}
  \centering
  \footnotesize
  \setlength{\tabcolsep}{4pt}
  \begin{tabular}{@{}>{\raggedright\arraybackslash}p{2.2cm}l>{\raggedright\arraybackslash}p{4.5cm}>{\raggedright\arraybackslash}p{7.2cm}@{}}
    \toprule
    \textbf{Defect Factor} & \textbf{Symbol} & \textbf{Multiplier Mapping} & \textbf{Family Merge Rule} \\
    \midrule
    Usability & $P_{\text{use}}$ & usable 1.00 / flawed 0.85 / broken 0.60 & General usability judge merged with severe skin tear, accessory drift, joint inversion, and darkening, capped at flawed when triggered. \\
    Clipping & $P_{\text{clip}}$ & none 1.00 / minor 0.90 / mod. 0.75 / sev. 0.55 & Static clipping, differential anim. clipping, hand poking, and cloth roof-piercing merged by worst severity. \\
    Action Compl. & $P_{\text{act}}$ & none 1.00 / minor 0.92 / mod. 0.80 / sev. 0.65 & Applied to partially truncated actions via 5-vote ordinal median; absent actions route to L7 checks. \\
    Z-Fight / Flicker & $P_{\text{zf/fl}}$ & none 1.00 / minor 0.98 / mod. 0.94 / sev. 0.88 & Same-facing coplanar geometry and video flicker grid merged by worst severity. \\
    Video Sync & $P_{\text{vid}}$ & consistent 1.00 / partial 0.95 / inconst. 0.85 & Capped at partial when video covers $<50\%$ of active \texttt{.blend} motion duration. \\
    Video Quality & $P_{\text{vq}}$ & none 1.00 / mild 0.98 / severe 0.95 & Deterministic resolution and Immerkaer noise ratio grading. \\
    Gait / Pose & $P_{\text{gait}}$ & normal 1.00 / abnormal 0.90 / reversed 0.80 & Active on displacement and temporal tasks; takes worst detected orientation or gait error. \\
    \bottomrule
  \end{tabular}
\end{table}

\paragraph{Weighting, Aggregation, and Sensitivity Ablation.}
To validate our six-layer weighting and geometric aggregation empirically---and verify that rankings do not depend on brittle hyperparameter choices---\cref{tab:app_weight_sens} evaluates alternative aggregation rules, weight schemes, leave-one-layer-out ablations, and 1,000-trial Monte Carlo weight perturbations across both the full 15-model 303-task leaderboard (4,545 deliveries) and the 189-delivery, 527-pair human calibration subset. Three conclusions emerge clearly. First, \textbf{our default six-layer geometric weighting achieves the strongest overall calibration}: geometric cross-layer aggregation outperforms arithmetic averaging on both pairwise agreement (81.78\% vs.\ 81.40\%) and ROC-AUC (0.9106 vs.\ 0.9082); calibrated six-layer weights outperform equal $1/6$ layer weights on both pairwise agreement (81.78\% vs.\ 81.40\%) and ROC-AUC (0.9106 vs.\ 0.9076); and weighting full-timeline motion at $\lambda_{\text{L7}} = 0.25$ outperforms a low-motion baseline ($\lambda_{\text{L7}} = 0.08$, 81.02\%) by $+0.76$ percentage points. Second, \textbf{leave-one-layer-out ablations validate each layer's contribution}: removing L6 Space \& Craft ($-1.89$ pp) or L7 Motion \& Video ($-1.32$ pp) causes the largest drops in calibration agreement, removing L2 Visual lowers ROC-AUC to 0.9067 and flips the rank-1 model on the 303-task board, and removing L3 Compliance or L4 Scene Structure likewise reduces pairwise agreement, whereas removing L1 Geometry leaves calibration agreement unchanged at 81.78\%, confirming its compact 7.2\% share as a foundational geometry check. Third, \textbf{rankings are highly stable under large perturbations}: across 1,000 uniform random perturbations of all six layer weights at $\pm 25\%$ and $\pm 50\%$ (up to $3\times$ relative layer swings), the 15-model leaderboard retains mean Spearman $\rho = 1.0000$ and $\rho = 0.9996$, preserves Rank 1 and exact Tier-1/Tier-3 boundaries in 100.0\% of trials, and maintains perfect $\rho = 1.000$ correlation with annotator Bradley-Terry Elo across all 1,000/1,000 runs.

\begin{table}[H]
  \caption{Weight sensitivity, aggregation, and leave-one-layer-out audit across the full 15-model 303-task leaderboard (4,545 deliveries) and the 527-pair calibration subset. Monte Carlo rows report mean [min] over 1,000 independent uniform perturbations across all six layers.}
  \label{tab:app_weight_sens}
  \centering
  \footnotesize
  \setlength{\tabcolsep}{4.0pt}
  \begin{tabular}{@{}lrrrrrrrr@{}}
    \toprule
    & \multicolumn{4}{c}{\textbf{303-Task 15-Model Board}} & \multicolumn{4}{c}{\textbf{527-Pair Calibration Subset}} \\
    \cmidrule(lr){2-5}\cmidrule(lr){6-9}
    \textbf{Weighting / Aggregation Scheme} & \textbf{Board $\rho$} & \textbf{Board $r$} & \textbf{Top-1} & \textbf{T1/T3} & \textbf{BT $\rho$} & \textbf{BT $r$} & \textbf{Pair Agr.} & \textbf{AUC} \\
    \midrule
    \textbf{Default 6-Layer (Geometric)} & \textbf{1.0000} & \textbf{1.0000} & \textbf{100\%} & \textbf{100\%} & \textbf{1.000} & \textbf{0.9614} & \textbf{81.78\%} & \textbf{0.9106} \\
    Default 6-Layer (Arithmetic) & 0.9964 & 0.9999 & 100\% & 100\% & 1.000 & 0.9617 & 81.40\% & 0.9082 \\
    Equal Layer Weights ($1/6$ each) & 1.0000 & 0.9998 & 100\% & 100\% & 1.000 & 0.9617 & 81.40\% & 0.9076 \\
    Low-Motion Weight ($\lambda_{\text{L7}} = 0.08$) & 1.0000 & 0.9997 & 100\% & 100\% & 1.000 & 0.9631 & 81.02\% & 0.9117 \\
    \midrule
    Monte Carlo $\pm 25\%$ (1,000 runs) & 1.0000 [.9964] & 1.0000 [.9999] & 100\% & 100\% & 1.000 & --- & 81.55\% & 0.9106 \\
    Monte Carlo $\pm 50\%$ (1,000 runs) & 0.9996 [.9964] & 0.9999 [.9995] & 100\% & 100\% & 1.000 & --- & 81.49\% & 0.9103 \\
    \midrule
    Leave-One-Out: Drop L1 Geometry & 1.0000 & 0.9999 & 100\% & 100\% & 1.000 & 0.9611 & 81.78\% & 0.9127 \\
    Leave-One-Out: Drop L2 Visual & 0.9964 & 0.9996 & 0\% & 100\% & 1.000 & 0.9561 & 81.21\% & 0.9067 \\
    Leave-One-Out: Drop L3 Compliance & 1.0000 & 0.9999 & 100\% & 100\% & 1.000 & 0.9622 & 81.59\% & 0.9120 \\
    Leave-One-Out: Drop L4 Scene Structure & 0.9964 & 0.9997 & 100\% & 100\% & 1.000 & 0.9614 & 81.40\% & 0.9083 \\
    Leave-One-Out: Drop L6 Space \& Craft & 1.0000 & 0.9996 & 100\% & 100\% & 1.000 & 0.9603 & 79.89\% & 0.9045 \\
    Leave-One-Out: Drop L7 Motion \& Video & 0.9964 & 0.9993 & 100\% & 100\% & 1.000 & 0.9639 & 80.46\% & 0.9108 \\
    \bottomrule
  \end{tabular}
\end{table}

\clearpage
\section{Full 15-Model Defect Trigger Rates}
\label{app:defects}

\begin{figure}[H]
  \centering
  \includegraphics[width=0.96\textwidth]{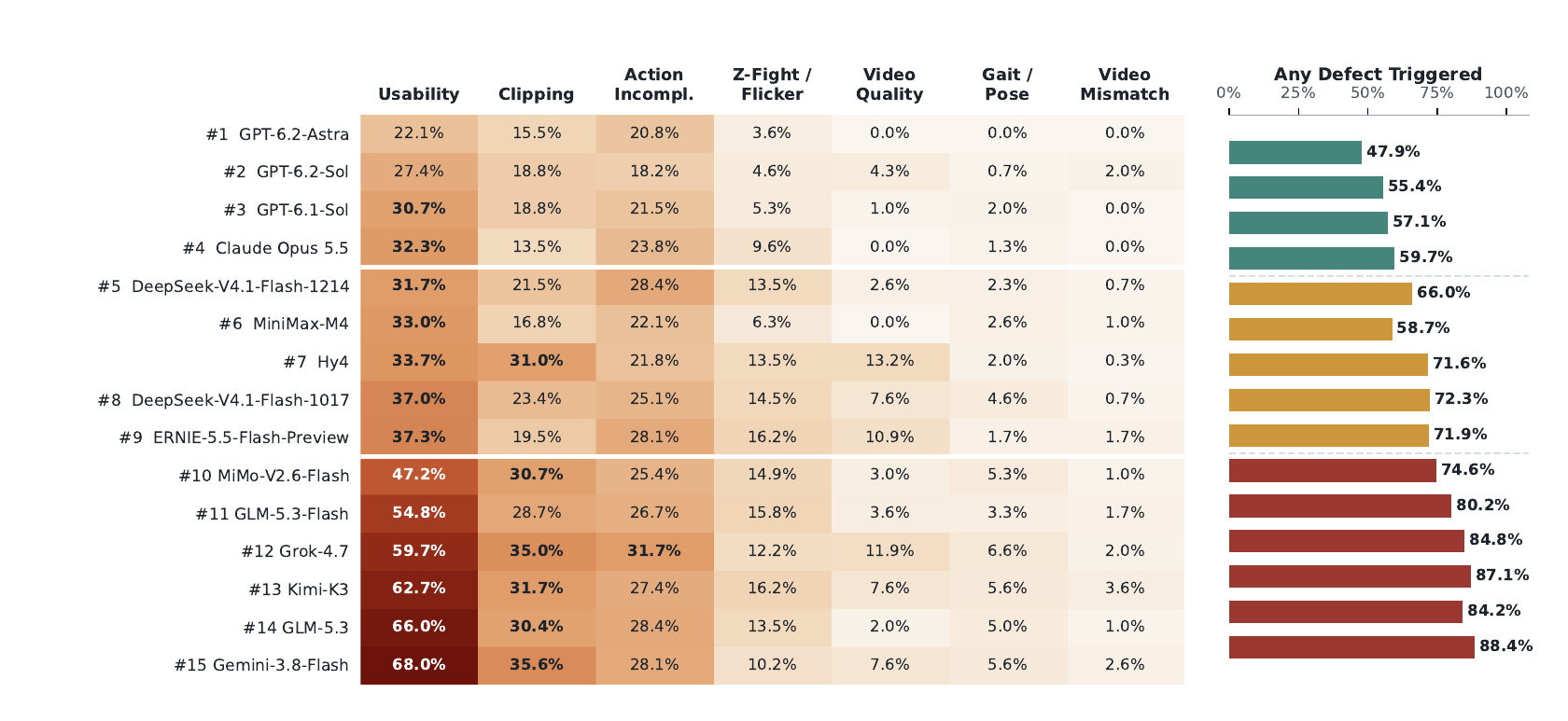}
  \caption{Measured trigger rates across 7 specialized defect families for all 15 frontier LLMs over 4,545 deliveries, ordered by overall rank. Horizontal dashed lines separate Tiers 1, 2, and 3; the right panel reports the fraction of tasks triggering any defect penalty.}
  \label{fig:defects}
\end{figure}

\cref{fig:defects} and \cref{tab:app_defects} report exact defect trigger rates---the proportion of 303 tasks with defect factor $< 1.0$---for all seven defect families across all 15 frontier LLMs and the 4,545-delivery aggregate.

\begin{table}[H]
  \caption{Exact defect factor trigger rates across all 15 frontier LLMs over 303 tasks each and 4,545 total deliveries.}
  \label{tab:app_defects}
  \centering
  \footnotesize
  \begin{tabular}{@{}lrrrrrrrr@{}}
    \toprule
    \textbf{Model} & \textbf{Usability} & \textbf{Clipping} & \textbf{Action} & \textbf{ZF/Flick} & \textbf{V-Qual} & \textbf{Gait} & \textbf{V-Sync} & \textbf{Any Defect} \\
    \midrule
    GPT-6.2-Astra & \textbf{22.1\%} & 15.5\% & 20.8\% & \textbf{3.6\%} & \textbf{0.0\%} & \textbf{0.0\%} & \textbf{0.0\%} & \textbf{47.9\%} \\
    GPT-6.2-Sol & 27.4\% & 18.8\% & \textbf{18.2\%} & 4.6\% & 4.3\% & 0.7\% & 2.0\% & 55.4\% \\
    GPT-6.1-Sol & 30.7\% & 18.8\% & 21.5\% & 5.3\% & 1.0\% & 2.0\% & \textbf{0.0\%} & 57.1\% \\
    Claude Opus 5.5 & 32.3\% & \textbf{13.5\%} & 23.8\% & 9.6\% & \textbf{0.0\%} & 1.3\% & \textbf{0.0\%} & 59.7\% \\
    DeepSeek-V4.1-Flash-1214 & 31.7\% & 21.5\% & 28.4\% & 13.5\% & 2.6\% & 2.3\% & 0.7\% & 66.0\% \\
    MiniMax-M4 & 33.0\% & 16.8\% & 22.1\% & 6.3\% & \textbf{0.0\%} & 2.6\% & 1.0\% & 58.7\% \\
    Hy4 & 33.7\% & 31.0\% & 21.8\% & 13.5\% & 13.2\% & 2.0\% & 0.3\% & 71.6\% \\
    DeepSeek-V4.1-Flash-1017 & 37.0\% & 23.4\% & 25.1\% & 14.5\% & 7.6\% & 4.6\% & 0.7\% & 72.3\% \\
    ERNIE-5.5-Flash-Preview & 37.3\% & 19.5\% & 28.1\% & 16.2\% & 10.9\% & 1.7\% & 1.7\% & 71.9\% \\
    MiMo-V2.6-Flash & 47.2\% & 30.7\% & 25.4\% & 14.9\% & 3.0\% & 5.3\% & 1.0\% & 74.6\% \\
    GLM-5.3-Flash & 54.8\% & 28.7\% & 26.7\% & 15.8\% & 3.6\% & 3.3\% & 1.7\% & 80.2\% \\
    Grok-4.7 & 59.7\% & 35.0\% & 31.7\% & 12.2\% & 11.9\% & 6.6\% & 2.0\% & 84.8\% \\
    Kimi-K3 & 62.7\% & 31.7\% & 27.4\% & 16.2\% & 7.6\% & 5.6\% & 3.6\% & 87.1\% \\
    GLM-5.3 & 66.0\% & 30.4\% & 28.4\% & 13.5\% & 2.0\% & 5.0\% & 1.0\% & 84.2\% \\
    Gemini-3.8-Flash & 68.0\% & 35.6\% & 28.1\% & 10.2\% & 7.6\% & 5.6\% & 2.6\% & 88.4\% \\
    \midrule
    \textbf{Overall, 4,545 deliveries} & \textbf{42.9\%} & \textbf{24.7\%} & \textbf{25.1\%} & \textbf{11.3\%} & \textbf{5.0\%} & \textbf{3.2\%} & \textbf{1.2\%} & \textbf{70.7\%} \\
    \bottomrule
  \end{tabular}
\end{table}

\clearpage
\section{Calibration Rankings and Cross-Judge Audits}
\label{app:calib}

\cref{tab:app_calib_models} compares human annotator Bradley-Terry rankings against Claude Opus 5 1-Vote, DeepSeek-V4.1-Flash-1017 3-Vote, and DeepSeek-V4.1-Flash-1017 5-Vote on the 189-delivery calibration set.

\begin{table}[H]
  \caption{Model-level annotator Bradley-Terry Elo rankings over 5,292 votes versus automated scores across verifier configurations.}
  \label{tab:app_calib_models}
  \centering
  \footnotesize
  \resizebox{\textwidth}{!}{%
  \begin{tabular}{@{}rlrrrrr@{}}
    \toprule
    \textbf{Human \#} & \textbf{Calibration Model} & \textbf{BT Elo [95\% CI]} & \textbf{Win Rate} & \textbf{Claude Opus 5} & \textbf{DeepSeek-V4.1} & \textbf{DeepSeek-V4.1} \\
    & & & & \textbf{1-Vote} & \textbf{Flash-1017 3-Vote} & \textbf{Flash-1017 5-Vote} \\
    \midrule
    1 & Claude Opus 5.5 & \textbf{1272} [1223, 1327] & 90.0\% & 0.720 / \#1 & 0.729 / \#1 & \textbf{0.749 / \#1} \\
    2 & MiniMax-M3 & 1135 [1091, 1182] & 74.9\% & 0.656 / \#3 & 0.707 / \#2 & \textbf{0.731 / \#2} \\
    3 & DeepSeek-V4.1-Flash-1017 & 1130 [1093, 1176] & 73.9\% & 0.657 / \#2 & 0.687 / \#3 & \textbf{0.714 / \#3} \\
    4 & Grok-4.7 & 1055 [1007, 1103] & 61.5\% & 0.615 / \#4 & 0.678 / \#4 & \textbf{0.685 / \#4} \\
    5 & GPT-6-Astra & 997 [907, 1074] & 49.8\% & 0.542 / \#5 & 0.613 / \#5 & \textbf{0.584 / \#5} \\
    6 & Kimi-K3 & 907 [873, 940] & 29.6\% & 0.495 / \#6 & 0.560 / \#6 & \textbf{0.559 / \#6} \\
    7 & Gemini-3.8-Flash & 888 [848, 934] & 25.8\% & 0.457 / \#7 & 0.527 / \#7 & \textbf{0.519 / \#7} \\
    8 & GPT-5.6-Sol & 843 [801, 878] & 16.1\% & 0.444 / \#8 & 0.517 / \#8 & \textbf{0.499 / \#8} \\
    9 & GLM-5.3 & 772 [740, 798] & 3.1\% & 0.335 / \#9 & 0.368 / \#9 & \textbf{0.382 / \#9} \\
    \bottomrule
  \end{tabular}}
\end{table}

\subsection{Cross-Judge Consistency Analysis}
\begin{figure}[H]
  \centering
  \includegraphics[width=0.98\textwidth]{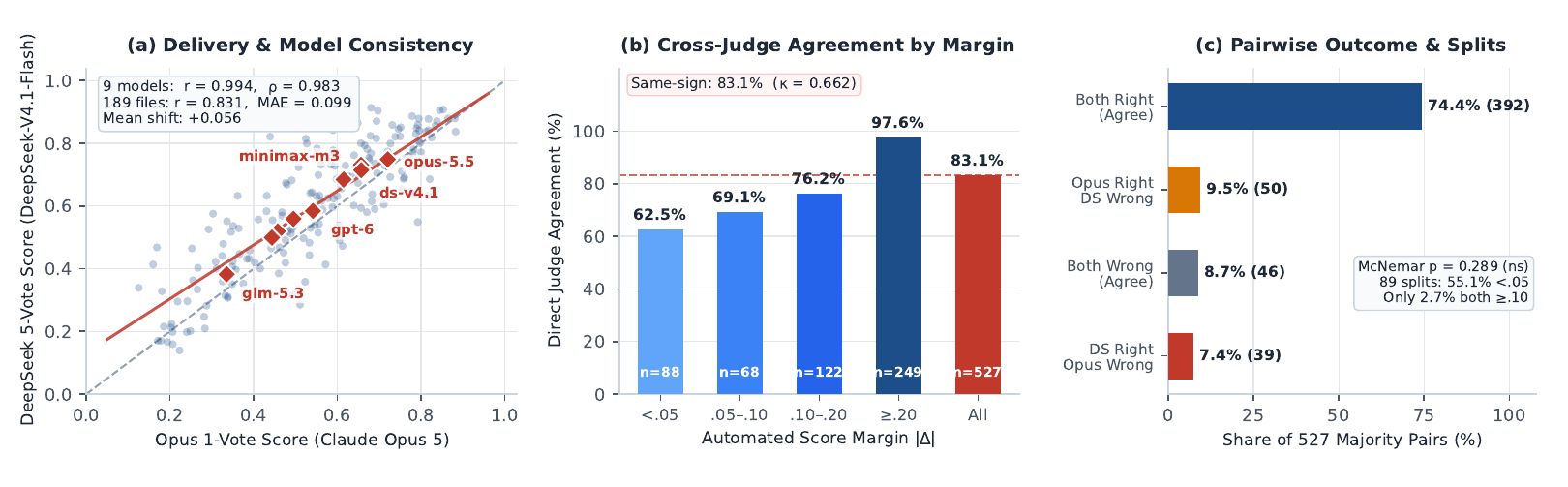}
  \caption{Cross-judge consistency between Claude Opus 5 1-Vote and DeepSeek-V4.1-Flash-1017 5-Vote on 189 calibration deliveries and 527 strict human-majority pairs: (a) per-delivery scores and 9 model centroids showing $r = 0.994$ board correlation and uniform +0.056 shift; (b) direct same-sign agreement rising monotonically to 97.6\% for margins $|\Delta| \ge 0.20$; (c) annotator-anchored outcome quadrants and split-margin decomposition showing only 2.7\% hard disagreements.}
  \label{fig:cross_judge}
\end{figure}

To evaluate whether MoMoBench rankings depend heavily on a single visual judge, \cref{fig:cross_judge} compares Claude Opus 5 1-Vote against DeepSeek-V4.1-Flash-1017 5-Vote on the same 189 calibration deliveries and 527 strict human-majority pairs. We note that Claude Opus 5 1-Vote reflects our earlier single-vote verifier whereas DeepSeek-V4.1-Flash-1017 5-Vote uses the finalized 5-vote multi-layer verifier; even across both judge-family and verifier-version differences, cross-judge stability remains high across three levels:
\begin{itemize}
  \item \textbf{Model-board stability:} Across the 9 calibration models, mean scores correlate at Pearson $r = 0.9935$ and Spearman $\rho = 0.9833$. Seven of nine positions match identically; the sole swap occurs between ranks 2 and 3, where Claude Opus 5 1-Vote places DeepSeek-V4.1-Flash-1017 at 0.6570 barely above MiniMax-M3 at 0.6565, whereas DeepSeek-V4.1-Flash-1017 5-Vote ranks MiniMax-M3 at 0.7311 above itself at 0.7143 in exact agreement with annotator Elo.
  \item \textbf{Pairwise agreement and disagreement structure:} Across all 527 strict-majority pairs, the two verifiers assign the same winner on 438 pairs---83.11\% direct directional agreement at Cohen's $\kappa = 0.6623$---including 392 pairs where both match annotator consensus and 46 where both miss. Agreement rises monotonically with automated score margin, from 62.5\% for $|\Delta| < 0.05$ to 69.1\% for $0.05$--$0.10$, 76.2\% for $0.10$--$0.20$, and 97.6\% for $|\Delta| \ge 0.20$. Among the 89 split pairs---39 where DeepSeek-V4.1-Flash-1017 5-Vote agrees with annotators and 50 where Claude Opus 5 1-Vote agrees, McNemar $p = 0.2891$---55.1\% involve near-tie margins below 0.05 on at least one verifier, and only 14 pairs---2.7\% of all 527 pairs---show opposing predictions with margins of at least 0.10 on both verifiers.
  \item \textbf{Delivery-level correlation and scale shift:} Individual scores across the 189 deliveries correlate at Pearson $r = 0.8306$ and Spearman $\rho = 0.8130$, with MAE 0.0991 and median absolute difference 0.0744. Mean scores shift uniformly upward by +0.0557 from Claude Opus 5 1-Vote at 0.5468 to DeepSeek-V4.1-Flash-1017 5-Vote at 0.6025, reflecting both refined calibration and slightly more lenient visual grading---corroborated by a controlled same-verifier A/B check on six tasks where DeepSeek-V4.1-Flash-1017 averaged +0.034 above Claude Opus 5.5 at MAE 0.088.
\end{itemize}

\clearpage
\section{Execution Efficiency and Fine-Grained 3D Technique Breakdown}
\label{app:scaling}

\cref{tab:app_efficiency} reports execution harnesses, configured reasoning effort, mean runtime, interaction volume, and score retention across all 15 frontier LLMs, and \cref{tab:app_tags} reports exact tier-level scores and defect trigger rates across the ten most frequent 3D production techniques.

\begin{table}[H]
  \caption{Per-model agent harness, reasoning effort, execution efficiency, and delivery reliability across 303 tasks each.}
  \label{tab:app_efficiency}
  \centering
  \footnotesize
  \setlength{\tabcolsep}{4pt}
  \resizebox{\textwidth}{!}{%
  \begin{tabular}{@{}rlllrrrrrr@{}}
    \toprule
    \textbf{\#} & \textbf{Model} & \textbf{Harness} & \textbf{Effort} & \textbf{Mean Hrs} & \textbf{Med. Msgs} & \textbf{Mean Msgs} & \textbf{Final $T$} & \textbf{Base $R$} & \textbf{Retention $T/R$} \\
    \midrule
    1 & GPT-6.2-Astra & Codex & xhigh & 1.54 & 104.0 & 109.7 & \textbf{0.7602} & 0.8369 & \textbf{90.8\%} \\
    2 & GPT-6.2-Sol & Codex & xhigh & 1.69 & 104.0 & 110.7 & 0.7572 & \textbf{0.8438} & 89.7\% \\
    3 & GPT-6.1-Sol & Codex & xhigh & \textbf{1.04} & 136.0 & 141.2 & 0.7460 & 0.8418 & 88.6\% \\
    4 & Claude Opus 5.5 & Claude Code & xhigh & 3.45 & 239.0 & 265.2 & 0.7411 & 0.8311 & 89.2\% \\
    5 & DeepSeek-V4.1-Flash-1214 & DSH & max & 1.95 & 625.0 & 674.9 & 0.7260 & 0.8341 & 87.0\% \\
    6 & MiniMax-M4 & Claude Code & max & 4.44 & 285.0 & 319.8 & 0.7175 & 0.8203 & 87.5\% \\
    7 & Hy4 & Claude Code & max & 1.66 & 345.0 & 375.1 & 0.7071 & 0.8262 & 85.6\% \\
    8 & DeepSeek-V4.1-Flash-1017 & DSH & max & 3.17 & 418.0 & 437.2 & 0.6973 & 0.8240 & 84.6\% \\
    9 & ERNIE-5.5-Flash-Preview & Claude Code & max & 4.54 & 874.0 & 926.9 & 0.6959 & 0.8129 & 85.6\% \\
    10 & MiMo-V2.6-Flash & Claude Code & max & 3.89 & 389.0 & 490.1 & 0.6563 & 0.7927 & 82.8\% \\
    11 & GLM-5.3-Flash & Claude Code & max & 3.62 & 482.0 & 594.4 & 0.6376 & 0.7771 & 82.0\% \\
    12 & Grok-4.7 & Claude Code & max & 2.02 & 381.0 & 469.3 & 0.6076 & 0.7740 & 78.5\% \\
    13 & Kimi-K3 & Kimi CLI & default & 3.05 & 177.0 & 193.8 & 0.5980 & 0.7598 & 78.7\% \\
    14 & GLM-5.3 & Claude Code & max & 4.21 & 669.0 & 761.7 & 0.5893 & 0.7452 & 79.1\% \\
    15 & Gemini-3.8-Flash & Claude Code & max & 1.44 & 265.0 & 284.3 & 0.5583 & 0.7284 & 76.6\% \\
    \bottomrule
  \end{tabular}}
\end{table}

\vspace{-4pt}
\begin{table}[H]
  \caption{Tier-level performance and defect trigger rates across the ten dominant 3D production techniques in MoMoBench.}
  \label{tab:app_tags}
  \centering
  \footnotesize
  \begin{tabular}{@{}lrrrrrrr@{}}
    \toprule
    \textbf{Dominant 3D Technique} & \textbf{Tasks} & \textbf{Tier 1 $T$} & \textbf{Tier 2 $T$} & \textbf{Tier 3 $T$} & \textbf{T1 $-$ T3} & \textbf{T1 Defect} & \textbf{T3 Defect} \\
    \midrule
    Rigging \& Posing & 36 & 0.765 & 0.727 & 0.566 & \textbf{+0.199} & 61.8\% & 89.8\% \\
    Shape Keys \& Expressions & 26 & \textbf{0.777} & 0.736 & 0.586 & +0.190 & 54.8\% & 86.5\% \\
    Articulated Mechanisms & 22 & 0.721 & 0.702 & 0.559 & +0.162 & 59.1\% & 90.2\% \\
    Physics Simulation & 27 & 0.723 & 0.667 & 0.569 & +0.154 & 58.3\% & 87.0\% \\
    Material Slots \& Variants & 36 & 0.776 & 0.735 & 0.629 & +0.146 & 48.6\% & 81.9\% \\
    Procedural Materials & 32 & 0.747 & 0.699 & 0.607 & +0.140 & 50.0\% & 80.7\% \\
    Text \& Annotations & 20 & 0.775 & 0.713 & 0.645 & +0.130 & 52.5\% & 80.0\% \\
    Camera Motion & 15 & 0.735 & 0.666 & 0.622 & +0.112 & 55.0\% & 85.6\% \\
    Modular \& Instancing & 44 & 0.765 & 0.738 & 0.663 & +0.103 & 50.0\% & 79.9\% \\
    Geometry nodes \& Param. & 19 & \textbf{0.661} & 0.635 & 0.588 & +0.073 & 65.8\% & 71.9\% \\
    \bottomrule
  \end{tabular}
\end{table}

\section{Cross-Harness Controlled Ablation}
\label{app:harness}

Because frontier LLMs on the full 303-task leaderboard run under a first-party CLI when available (Codex, Claude Code, DSH, or Kimi CLI) and standardized Claude Code otherwise, a natural question is how much of a model's score and delivery efficiency depends on the execution harness itself. We conduct a complete controlled cross-harness study on a macro-balanced 101-task subset containing exactly one task per leaf category---46 Environments \& Spaces, 31 Objects \& Vehicles, and 24 Characters \& Creatures, including all 21 calibration tasks---whose model-level means correlate at Pearson $r = 0.992$ with the full 303-task board. We evaluate two representative models across alternative harnesses with full 101/101 scored coverage on every configuration: Tier-1 leader GPT-6.2-Astra under native Codex and Claude Code, and Tier-2 native-DSH model DeepSeek-V4.1-Flash-1017 under native DSH, Claude Code, and Codex.

\begin{table}[H]
  \caption{Complete 101/101 cross-harness controlled ablation on the macro-balanced 101-task subset. Panel A compares the same base model across different harnesses on all 101 matched tasks; Panel B compares both models under identical shared harnesses on all 101 tasks. Two-sided $p$-values come from 10,000-resample paired bootstrap tests.}
  \label{tab:app_harness}
  \centering
  \footnotesize
  \setlength{\tabcolsep}{3.5pt}
  \resizebox{\textwidth}{!}{%
  \begin{tabular}{@{}llrrrrrrrrrrr@{}}
    \toprule
    \textbf{Model} & \textbf{Harness} & \textbf{Scored} & \textbf{No-MP4} & \textbf{Med.\ Min} & \textbf{Final $T$} & \textbf{Base $R$} & \textbf{$T/R$} & \textbf{Any Def.} & \textbf{Env} & \textbf{Obj} & \textbf{Char} \\
    \midrule
    \multicolumn{12}{@{}l}{\textit{Panel A1: GPT-6.2-Astra across native Codex vs.\ Claude Code ($n = 101$) --- $\Delta T = -0.0063$, $p = 0.6607$}} \\
    GPT-6.2-Astra & Codex (native) & 101 / 101 & \textbf{0} & 84.5 & \textbf{0.7817} & \textbf{0.8444} & \textbf{92.6\%} & \textbf{42.6\%} & \textbf{0.7819} & \textbf{0.7943} & 0.7652 \\
    GPT-6.2-Astra & Claude Code & 101 / 101 & \textbf{0} & \textbf{74.4} & 0.7755 & 0.8400 & 92.3\% & 44.6\% & 0.7741 & 0.7512 & \textbf{0.8095} \\
    \midrule
    \multicolumn{12}{@{}l}{\textit{Panel A2: DeepSeek-V4.1-Flash-1017 across DSH, Claude Code, and Codex ($n = 101$) --- CC vs.\ DSH $+0.0081$ ($p = 0.5981$); Codex vs.\ DSH $-0.0899$ ($p < 0.0001$)}} \\
    DeepSeek-V4.1-Flash-1017 & DSH (native) & 101 / 101 & \textbf{0} & \textbf{160.2} & 0.7291 & \textbf{0.8416} & 86.6\% & 65.3\% & 0.7293 & 0.7394 & 0.7153 \\
    DeepSeek-V4.1-Flash-1017 & Claude Code & 101 / 101 & \textbf{0} & 381.6 & \textbf{0.7372} & 0.8374 & \textbf{88.0\%} & \textbf{64.4\%} & \textbf{0.7353} & \textbf{0.7491} & \textbf{0.7253} \\
    DeepSeek-V4.1-Flash-1017 & Codex & 101 / 101 & 20 & 285.9 & 0.6391 & 0.7900 & 80.9\% & 85.1\% & 0.6666 & 0.6539 & 0.5674 \\
    \midrule
    \multicolumn{12}{@{}l}{\textit{Panel B: Shared-harness model comparison ($n = 101$) --- Shared Claude Code $\Delta T = +0.0383$ ($p = 0.0228$, 66/35 wins); Shared Codex $\Delta T = +0.1426$ ($p < 0.0001$, 80/21 wins)}} \\
    GPT-6.2-Astra & Claude Code & 101 / 101 & \textbf{0} & \textbf{74.4} & \textbf{0.7755} & \textbf{0.8400} & \textbf{92.3\%} & \textbf{44.6\%} & \textbf{0.7741} & \textbf{0.7512} & \textbf{0.8095} \\
    DeepSeek-V4.1-Flash-1017 & Claude Code & 101 / 101 & \textbf{0} & 381.6 & 0.7372 & 0.8374 & 88.0\% & 64.4\% & 0.7353 & 0.7491 & 0.7253 \\
    GPT-6.2-Astra & Codex & 101 / 101 & \textbf{0} & \textbf{84.5} & \textbf{0.7817} & \textbf{0.8444} & \textbf{92.6\%} & \textbf{42.6\%} & \textbf{0.7819} & \textbf{0.7943} & \textbf{0.7652} \\
    DeepSeek-V4.1-Flash-1017 & Codex & 101 / 101 & 20 & 285.9 & 0.6391 & 0.7900 & 80.9\% & 85.1\% & 0.6666 & 0.6539 & 0.5674 \\
    \bottomrule
  \end{tabular}}
\end{table}

\cref{tab:app_harness} establishes three key findings across all 101 matched tasks. First, \textbf{final quality is statistically invariant across compatible mainstream harnesses}: switching GPT-6.2-Astra from native Codex to Claude Code shifts total score by only $\Delta T = -0.0063$ ($p = 0.6607$), with base score $R$ within $0.0044$ and retention $T/R$ virtually unchanged at 92.6\% versus 92.3\% while median runtime improves slightly from 84.5 to 74.4 minutes. Likewise, moving DeepSeek-V4.1-Flash-1017 from native DSH to Claude Code produces a non-significant $\Delta T = +0.0081$ ($p = 0.5981$) with identical 0/101 missing-video rate, though median wall-clock time increases by $2.38\times$ from 160.2 to 381.6 minutes. Second, \textbf{controlling the harness completely preserves cross-tier model separation}: under the exact same Claude Code scaffold across all 101 tasks, GPT-6.2-Astra still outperforms DeepSeek-V4.1-Flash-1017 by $+0.0383$ ($p = 0.0228$, 66 wins to 35), driven primarily by superior score retention (92.3\% vs.\ 88.0\% and 44.6\% vs.\ 64.4\% defect rate) despite nearly identical base scores ($R = 0.8400$ vs.\ $0.8374$). This directly rules out scaffold artifacts as the source of MoMoBench's tier separation. Third, \textbf{forcing a mismatched non-native harness causes severe operational and quality degradation}: placing DeepSeek-V4.1-Flash-1017 inside Codex drops final score by $-0.0899$ relative to native DSH ($p < 0.0001$) and $-0.0980$ relative to Claude Code ($p < 0.0001$), raises defect trigger rate by $+19.8$ percentage points to 85.1\%, causes 20/101 tasks to fail deliverable \texttt{.mp4} rendering (vs.\ 0/101 under DSH and Claude Code), and hits Characters \& Creatures hardest at 0.5674. Together, these complete 101/101 controls empirically validate MoMoBench's evaluation protocol: models should run in their first-party harness when available and in a verified cross-family scaffold such as Claude Code otherwise---where both non-Anthropic controls (GPT-6.2-Astra and DeepSeek-V4.1-Flash-1017) show zero significant degradation and every Claude Code model on the 303-task board achieves 303/303 L0 pass with at most one missing video---rather than being forced into a vendor-specific mismatched scaffold such as Codex for non-GPT models, while shared-harness controls confirm that model-capability rankings remain robust.

\section{Data Provenance and De-Identification}
\label{app:provenance}

All 303 benchmark briefs are derived from real-world 3D production specifications collected through authorized curation channels and manually rewritten from scratch prior to inclusion. During rewriting, all client identifiers, personal details, proprietary brand names, confidential project codes, and third-party copyrighted asset references were removed and replaced with generic creative descriptions. Every task brief and rubric consists solely of original evaluation text free of privacy or licensing encumbrances.

\end{document}